%% file: main.tex
\pdfoutput=1
\documentclass[10pt,twocolumn,letterpaper]{article}
\usepackage[pagenumbers]{cvpr}
\usepackage{tabularx}
\usepackage{rotating}
\usepackage{pdflscape}
\newcolumntype{Y}{>{\raggedright\arraybackslash}X}
\input{preamble}

\input{tables/omni/supp_omni_macros}

\definecolor{cvprblue}{rgb}{0.21,0.49,0.74}
\usepackage[breaklinks,colorlinks,allcolors=cvprblue]{hyperref}

\title{Don't Waste Tokens: Relaxed Resampling Speculative Decoding (RRSD) for Autoregressive Image Generation}

\author{
Juhyung Ha \qquad Yu Wang \qquad Frangil M Ramirez \qquad David J Crandall\\
Indiana University\\
{\tt\small \{juhha, yw173, fraramir, djcran\}@iu.edu}
}

\begin{document}
\twocolumn[{%
    \maketitle
    \input{figures/rrsd_teaser}
}]
\input{sec/0_abstract}
\input{sec/1_intro}
\input{sec/2_related_work}
\input{sec/3_method}
\input{tables/table1}
\input{tables/table2}
\input{tables/table3}
\input{tables/table4}
\input{sec/4_experiments}
\raggedbottom
\input{sec/5_conclusion}
{
    \small
    \bibliographystyle{ieeenat_fullname}
    \bibliography{main}
}

\clearpage
\onecolumn
\begin{center}
    {\Large \textbf{Supplementary Material}}
\end{center}
\vspace{0.5em}
\suppressfloats[t]
\raggedbottom
\appendix
\numberwithin{equation}{section}
\numberwithin{figure}{section}
\numberwithin{table}{section}
\numberwithin{algorithm}{section}

{\setlength{\emergencystretch}{1em}
\input{sec/appendix_implementation}
\par}
\clearpage
\input{sec/appendix_interchangeability}
\clearpage
\input{sec/appendix_algorithms}

\FloatBarrier
\clearpage
\input{sec/appendix_additional_experiments}
\FloatBarrier
\clearpage
\input{sec/appendix_qualitative}

\end{document}

%% file: preamble.tex
\usepackage{multirow}
\usepackage{algorithm}
\usepackage{algpseudocode}
\newcounter{algpanel}[algorithm]

\usepackage{placeins}
\algrenewcommand\algorithmicrequire{\textbf{Input:}}
\algrenewcommand\algorithmicensure{\textbf{Output:}}

%% file: tables/omni/supp_omni_macros.tex
\usepackage{adjustbox}

\newcommand{\overcap}{--\textsuperscript{$\ddagger$}}
\newcommand{\setting}[1]{{\scriptsize #1}}

%% file: figures/rrsd_teaser.tex
\begin{minipage}{\textwidth}
\centering
\captionsetup{type=figure}
\includegraphics[width=\linewidth]{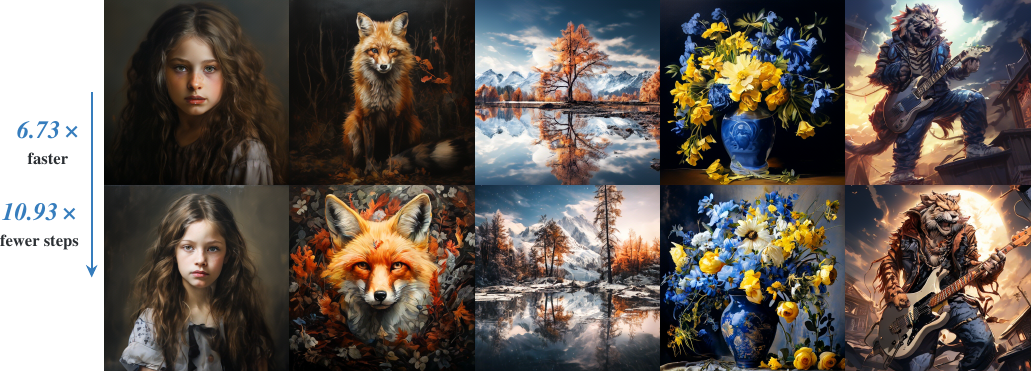}
\caption{\textbf{Standard AR decoding and RRSD on Lumina-mGPT.}
Images are generated with standard AR decoding (top) and RRSD
(bottom). On PartiPrompts, RRSD uses $10.93\times$ fewer decoding
steps on average and achieves a $6.73\times$ wall-clock speedup
over standard AR decoding.}
\label{fig:rrsd_teaser}
\end{minipage}

%% file: sec/0_abstract.tex
\begin{abstract}
Speculative decoding accelerates autoregressive image generation by
verifying several proposed tokens in a single forward pass. At the
first rejection, standard speculative decoding commits a replacement
and ends the pass because predictions for later positions were
computed using the rejected token. We introduce Relaxed Resampling
Speculative Decoding (RRSD), which uses visual token similarity to
decide when verification can continue. RRSD draws replacement
candidates from the target distribution and commits the first one
sufficiently similar to the rejected token in the visual codebook.
It then verifies later proposals using the predictions from the same
pass, relaxing exact sampling from the target distribution.
We evaluate RRSD with both self-speculative and draft-based decoding.
On MS-COCO, self-speculative RRSD achieves speedups of $6.06\times$
on LlamaGen-XL and $6.25\times$ on Lumina-mGPT over standard
autoregressive decoding. On LlamaGen-XL, all four image quality
scores improve even though the target model assigns lower likelihood
to the generated tokens. On Lumina-mGPT, prompt alignment and
aesthetic quality remain comparable to autoregressive decoding,
while preference scores decline.
\end{abstract}

%% file: sec/1_intro.tex
\section{Introduction}
\label{sec:intro}

Autoregressive (AR) image models generate an image one token at a
time~\cite{ramesh_dalle,yu_parti,chameleon_team,sun2024llamagen,liu2025luminamgpt}. At high resolutions, a
single image can contain thousands of tokens, each requiring a forward
pass through the model. For example, Lumina-mGPT runs its 7B-parameter
transformer more than 2{,}000 times to generate a single
$768\times768$ image~\cite{liu2025luminamgpt}. Committing multiple
tokens in a single forward pass reduces the number of times the model
must run to generate an image.

Speculative decoding~\cite{stern_blockwise,leviathan_speculative,chen_speculative_sampling}
uses a draft-and-verify procedure: a drafter proposes a block of tokens,
and the target model evaluates all proposed positions in parallel.
The proposals can come from a small auxiliary model, as in
LANTERN~\cite{jang2025lantern}, or from the target model's own predictions
in a previous pass, as in Speculative Jacobi Decoding
(SJD)~\cite{teng2025sjd}. The decoder checks the proposals from left to
right. At the first rejection, it samples a replacement and commits the
accepted prefix together with that replacement. Because the predictions
at later positions were conditioned on the rejected token, standard
speculative decoding discards them. SJD reuses them to form its next
draft, but commitment in the current pass still ends at the replacement.

The speedup of speculative decoding therefore depends on how many
proposals the decoder accepts before the first rejection. One way to
extend the accepted prefix is to change how proposals are generated
so that more of them pass verification~\cite{so2026scd,kang2026sjdpac}.
Another is to relax the acceptance rule itself. Relaxed speculative
decoding allows the decoder to retain a proposal that standard
verification would reject, but it no longer guarantees exact sampling
from the target distribution. For example, GSD~\cite{so_gsd} verifies
proposals at the level of token groups, while CSD~\cite{wang_csd}
adjusts the acceptance rule at each position according to the entropy
of the target distribution.

Image generation offers a natural reason to relax the acceptance rule.
Distinct visual tokens can represent similar patches, so a proposal
that fails verification can still be a plausible choice for that
position~\cite{jang2025lantern}. LANTERN~\cite{jang2025lantern} and
LANTERN++~\cite{park2025lanternpp} use this observation by counting
the target probability mass of nearby visual tokens toward acceptance
of the proposed token. In this study, we ask whether, once a proposal is rejected
and replaced, the decoder can still commit tokens at later positions
in the same pass.

We introduce \textbf{Relaxed Resampling Speculative Decoding (RRSD)},
which uses visual token similarity to decide whether to continue
verification after a rejection. RRSD samples replacement candidates
from the target distribution and compares each candidate's codebook
embedding with that of the rejected token. If it finds a sufficiently
similar candidate, it commits that candidate and continues verifying
later proposals in the same forward pass. Otherwise, the pass ends.
Continuing after a replacement is approximate because the predictions
for later positions were computed with the rejected token in their
context. In RRSD, we combine three mechanisms: Target Resampling,
First-Hit Selection, and Relaxed Continuation. Using these, RRSD accelerates AR
image generation in multiple experiments while preserving image quality.

%% file: sec/2_related_work.tex
\section{Related Work}
\label{sec:related_work}

\subsection{Autoregressive Image Generation}
\label{sec:related_work_ar}

Visual tokenizers such as VQ-VAE~\cite{oord_vqvae} and
VQGAN~\cite{esser_vqgan} represent an image as a grid of discrete
tokens drawn from a learned codebook~\cite{razavi_vqvae2,yu_magvit2}. LlamaGen~\cite{sun2024llamagen}
models these tokens autoregressively for image synthesis.
Multimodal models such as Lumina-mGPT~\cite{liu2025luminamgpt},
Emu3~\cite{wang_emu3}, and Janus-Pro~\cite{chen_januspro} also use
next-token prediction to generate images. RRSD uses the visual
tokenizer's codebook embeddings to compare a rejected token with
its proposed replacement during decoding.

\subsection{Speculative Decoding for Autoregressive Image Generation}
\label{sec:related_work_speculative}

In a common speculative decoding setup, a smaller draft model proposes
a sequence of tokens, and the target model evaluates all proposed
positions in a single forward pass~\cite{leviathan_speculative,chen_speculative_sampling}.
The decoder verifies the proposals from left to right using the
probabilities assigned by the draft and target models. At the first
rejection, it samples a replacement from a correction distribution
that accounts for the difference between the two models' predictions.
This correction preserves the target distribution over the generated
sequence. The drafter can also use information from the target model~\cite{cai_medusa}:
EAGLE~\cite{li_eagle} uses the target model's hidden features to
generate proposals for language generation. In autoregressive image
generation, LANTERN~\cite{jang2025lantern} uses an auxiliary drafter
to propose visual tokens for verification.

The target model can also generate its own
proposals~\cite{song_parallel,santilli_jacobi,fu_lookahead}. For autoregressive
image generation, Speculative Jacobi Decoding (SJD)~\cite{teng2025sjd}
uses predictions from one forward pass to draft visual tokens for the
next. Given these draft tokens, the model computes a new distribution
at each position in parallel, conditioning on the draft tokens that
precede it. SJD then verifies each proposal from left to right by
comparing its probability under the new distribution with the
probability under which it was sampled. At the first rejection, SJD
samples a replacement and commits the output through that position.
For the remaining positions, it samples new candidates from the
distributions already computed in the current pass and carries them
into the next iteration.

Several methods build on SJD by changing how draft tokens are updated
between passes~\cite{teng_sjd2}. SCD~\cite{so2026scd} couples sampling across successive
Jacobi iterations so that similar predictions are more likely to
produce the same draft token. SJD++~\cite{teng_sjdpp} retains
high-confidence draft tokens after verification and resamples the
remaining positions. PathExplore~\cite{lei_pathspec} expands the search
by exploring multiple draft sequences in parallel.
SJD-PAC~\cite{kang2026sjdpac} constructs several proposal paths around
a resampled token and continues checking later proposals after the
first rejection. Proposals that pass these checks are retained for the
next iteration. RRSD uses similarity between the rejected token and
its replacement to decide whether later tokens can be committed in
the current pass.

\subsection{Relaxed Speculative Decoding}
\label{sec:related_work_relaxed}

Standard speculative decoding preserves the target model's output
distribution through its verification and resampling rules. Relaxed
speculative decoding relaxes this constraint to accept
a longer prefix of the draft in a single
pass~\cite{kim_bild,bachmann_judge,narasimhan_cascades}.
For language generation, Fuzzy Speculative Decoding~\cite{holsman2025fuzzy}
uses the divergence between the draft and target distributions to decide
whether to accept a proposed token. The tolerance for this divergence
controls the trade-off between decoding speed and generation quality.
DIVERSED~\cite{pmlr-v300-wang26d} instead verifies proposals against a
weighted mixture of the draft and target distributions, with the weight
learned as a function of the task and the current context.

In autoregressive image generation, distinct visual tokens can
represent similar patches. LANTERN~\cite{jang2025lantern} uses this
observation to relax verification: a proposal can be accepted using
target probability mass assigned to neighboring tokens in the visual
codebook. A total variation constraint limits how much probability mass
can be redistributed. LANTERN++~\cite{park2025lanternpp} combines
static tree drafting~\cite{miao_specinfer,li_eagle2} with a
multiplicative relaxation constraint. GSD~\cite{so_gsd} verifies
proposals using the probability mass of context-dependent token groups,
while CSD~\cite{wang_csd} adjusts acceptance according to the entropy
of the target distribution. RRSD uses visual similarity after a proposal
has been rejected: it compares the rejected token with its replacement
to decide whether verification can continue at later positions in the
same pass.

%% file: sec/3_method.tex
\section{Method}
\label{sec:method}

\subsection{Preliminaries: Speculative Decoding}
\label{sec:preliminaries}

We describe one verification pass of speculative
decoding~\cite{leviathan_speculative,chen_speculative_sampling}.
Let $s$ denote the committed prefix and $\mathcal{V}$ the vocabulary
of visual tokens. Given $s$, the verifier receives a block of $L$
draft tokens $x_{1:L}=(x_1,\ldots,x_L)$. For each position $i$,
let $q_i$ denote the proposal distribution from which $x_i$ was
sampled. These distributions can come from an auxiliary draft model
or from the target model's predictions in an earlier Jacobi
iteration~\cite{teng2025sjd}.

Given the draft block, the target model uses parallel decoding
(\textsc{ParallelDecoding} in Alg.~\ref{alg:sd_rrsd}) to compute the next-token
distributions at all proposed positions in a single forward pass.
At position $i$, this distribution is
\begin{equation}
\label{eq:target_verification}
p_i(v) = P_\theta(v \mid s, x_{<i}), \qquad
v \in \mathcal{V}, \quad i=1,\ldots,L,
\end{equation}
where $x_{<i}=(x_1,\ldots,x_{i-1})$ denotes the draft tokens preceding
position $i$. All $p_i$ are computed before verification, so each
distribution is conditioned on the original draft prefix.

The verifier checks the draft tokens from left to right. At position
$i$, it accepts the proposed token $x_i$ with probability
\begin{equation}
\label{eq:sd_acceptance}
\alpha_i = \min\!\left(1, \frac{p_i(x_i)}{q_i(x_i)}\right).
\end{equation}
For each token it checks, the verifier draws $u \sim \mathcal{U}(0,1)$.
If $u < \alpha_i$, it commits $x_i$ and proceeds to the next position.

At the first rejection ($u \ge \alpha_i$), the verifier draws a
correction token $y_i \sim r_i$, commits it, and ends the current pass.
For each $v \in \mathcal{V}$, the acceptance step accounts for
probability mass $\min(p_i(v),q_i(v))$. The residual distribution is
\begin{equation}
\label{eq:sd_residual}
r_i(v) =
\frac{[p_i(v)-q_i(v)]_+}
     {\sum_{w\in\mathcal{V}} [p_i(w)-q_i(w)]_+},
\qquad [a]_+ = \max(a,0).
\end{equation}
The numerator keeps the probability mass still needed for token $v$,
and the denominator sums this mass over the vocabulary to normalize
$r_i$. Together, acceptance and residual resampling ensure that the
token committed at position $i$ follows the target distribution $p_i$.

Replacing $x_i$ with $y_i$ changes the prefix for every subsequent
position. For example, $p_{i+1}$ was computed with $x_i$ as the most
recent token, whereas the committed prefix now ends in $y_i$. The two
prefixes may yield different next-token distributions. Standard
speculative decoding therefore ends the pass at position $i$
(Alg.~\ref{alg:sd_rrsd}~(a)), even though the target model has already
computed predictions for later positions.

\subsection{Relaxed Resampling Speculative Decoding}
\label{sec:rrsd}

\input{figures/rrsd_overview}

Relaxed Resampling Speculative Decoding (RRSD) modifies how the
verifier handles a rejected proposal (Fig.~\ref{fig:rrsd_overview}).
When $x_i$ is rejected, RRSD samples replacement candidates from
$p_i$ and compares their codebook embeddings with that of $x_i$.
If it finds a sufficiently similar candidate, it commits that
replacement and continues verifying subsequent proposals using the
distributions $p_{i+1:L}$ computed in the same forward pass.
This continuation is approximate because those distributions were
conditioned on a draft prefix that included $x_i$.

RRSD combines three mechanisms to continue verification after a rejection (Alg.~\ref{alg:sd_rrsd}(b)).
\begin{enumerate}[leftmargin=*,itemsep=1pt,topsep=2pt]
    \item \textbf{Relaxed Continuation.} If a candidate qualifies, RRSD commits it and uses the predictions already computed in this pass to verify the remaining proposals. If none qualifies, the pass ends.
    \item \textbf{Target Resampling.} RRSD draws replacement candidates from $p_i$. This allows it to consider tokens that have positive target probability but zero probability under the residual distribution $r_i$.
    \item \textbf{First-Hit Selection.} RRSD considers up to $K$ independent draws in sampling order and selects the first candidate whose codebook similarity to the rejected token $x_i$ meets the threshold $\tau$.
\end{enumerate}
At the end of a verification pass, RRSD prepares the committed prefix
and the next draft for the following iteration. If a draft token was
replaced, \textbf{State Update} recomputes the cached keys and values
affected by the replacement so that the next pass conditions on the
tokens actually committed. \textbf{Adaptive Continuation} reuses
candidates from the uncommitted suffix to form the next draft
(Sec.~\ref{sec:state_update_ac}).

\begingroup
\makeatletter
\def\theHALG@line{\thealgorithm.\arabic{algpanel}.\arabic{ALG@line}}
\makeatother
\algtext*{EndIf}
\algtext*{EndFor}
\begin{algorithm}[t]
\caption{Verification and token commitment after rejection in standard speculative decoding and RRSD.}
\label{alg:sd_rrsd}
\small
\noindent\textbf{Input:} context $s$, draft length $L$; threshold $\tau$ and trial budget $K$ for (b).\\
\textbf{Output:} tokens committed in the current pass.
\medskip\hrule\medskip

\refstepcounter{algpanel}\label{alg:standard_sd}
\noindent\textbf{(\alph{algpanel}) Standard speculative decoding}
\begin{algorithmic}[1]
\State $x_{1:L} \gets \Call{SpeculativeDecoding}{s,L}$
\State $p_{1:L} \gets \Call{ParallelDecoding}{s,x_{1:L}}$ \Comment{Eq.~\eqref{eq:target_verification}}
\For{$i=1,\ldots,L$}
  \State $u \sim \mathcal{U}(0,1)$
  \If{$u < \alpha_i$} \Comment{Eq.~\eqref{eq:sd_acceptance}}
    \State \textbf{Accept} $x_i$
  \Else
    \State $z \sim r_i$;\; \textbf{Commit} $z$;\; \textbf{break} \Comment{Eq.~\eqref{eq:sd_residual}}
  \EndIf
\EndFor
\end{algorithmic}

\medskip\hrule\medskip
\refstepcounter{algpanel}\label{alg:rrsd}
\noindent\textbf{(\alph{algpanel}) RRSD}
\begin{algorithmic}[1]
\State $x_{1:L} \gets \Call{SpeculativeDecoding}{s,L}$
\State $p_{1:L} \gets \Call{ParallelDecoding}{s,x_{1:L}}$ \Comment{Eq.~\eqref{eq:target_verification}}
\State $\mathit{relaxed} \gets \mathrm{false}$
\For{$i=1,\ldots,L$}
  \State $u \sim \mathcal{U}(0,1)$
  \If{$u < \alpha_i$} \Comment{Eq.~\eqref{eq:sd_acceptance}}
    \State \textbf{Accept} $x_i$
  \Else
    \Statex \hspace{\dimexpr\algorithmicindent+\algorithmicindent\relax}\textit{// Target Resampling (Section~\ref{sec:target_resampling})}
    \State $y_i^{(1)},\ldots,y_i^{(K)} \overset{\mathrm{i.i.d.}}{\sim} p_i$
    \Statex \hspace{\dimexpr\algorithmicindent+\algorithmicindent\relax}\textit{// First-Hit Selection (Section~\ref{sec:first_hit})}
    \State $y \gets \Call{FirstHit}{x_i,(y_i^{(1)},\ldots,y_i^{(K)}),\tau}$ \Comment{Eq.~\eqref{eq:codebook_similarity}}
    \Statex \hspace{\dimexpr\algorithmicindent+\algorithmicindent\relax}\textit{// Relaxed Continuation (Section~\ref{sec:relaxed_continuation})}
    \If{$y \ne \bot$}
      \State \textbf{Commit} $y$;\; $\mathit{relaxed} \gets \mathrm{true}$;\; \textbf{continue}
    \EndIf
    \If{not $\mathit{relaxed}$}
      \State $z \sim r_i$;\; \textbf{Commit} $z$ \Comment{Eq.~\eqref{eq:sd_residual}}
    \EndIf
    \State \textbf{break}
  \EndIf
\EndFor
\Statex \textit{// State Update \& Adaptive Continuation (Section~\ref{sec:state_update_ac})}
\State $\Call{StateUpdate}{}$
\State $(x', q') \gets \textsc{AC}(x_{k:L}, q_{k:L}, p_{k:L})$ \Comment{Eq.~\eqref{eq:adaptive_continuation}}
\end{algorithmic}

\medskip
\footnotesize
\noindent \textsc{FirstHit} returns the first draw $y$ satisfying
$\kappa(x_i,y)\ge\tau$, or $\bot$ if none qualifies.
$\mathit{relaxed}$ indicates whether RRSD has committed a
similarity-gated replacement in the current pass.
\end{algorithm}
\endgroup

\subsubsection{Relaxed Continuation}
\label{sec:relaxed_continuation}

Relaxed Continuation uses visual token similarity to decide whether
verification can proceed beyond a rejected proposal. LANTERN and
LANTERN++ use codebook neighborhoods when verifying a draft token,
motivated by the observation that distinct visual tokens can represent
similar image patches~\cite{jang2025lantern,park2025lanternpp}.
In RRSD, the comparison takes place after rejection: given a rejected
token $x_i$ and a replacement candidate $y$, the verifier compares
their codebook embeddings to decide whether to commit $y$ and continue
using the predictions already computed for later positions.

Let $e(v)\in\mathbb{R}^d$ denote the codebook embedding of a visual
token $v\in\mathcal{V}$. For two tokens $a,b\in\mathcal{V}$, we define
their similarity as the cosine of the angle between their embeddings:
\begin{equation}
\label{eq:codebook_similarity}
\kappa(a,b) =
\frac{e(a)^\top e(b)}
     {\lVert e(a)\rVert_2\,\lVert e(b)\rVert_2}.
\end{equation}
A replacement candidate $y$ is eligible for continuation if
$\kappa(x_i,y)\ge\tau$, where $\tau\in[0,1]$ is the similarity
threshold.

Given an eligible replacement $y$ at position $i$, RRSD commits $y$
and continues verifying the remaining proposals using the predictions
computed in the current pass. If no eligible replacement is found,
the pass ends. If this is the first rejection in the pass, the verifier
draws a correction token from $r_i$ and commits it at position $i$.
If an earlier proposal has already been replaced, the verifier leaves
position $i$ uncommitted so that it can be evaluated in the next pass
under the updated prefix.

\subsubsection{Target Resampling}
\label{sec:target_resampling}

After a rejection at position $i$, standard speculative decoding
draws a correction token from the residual distribution $r_i$
(Eq.~\eqref{eq:sd_residual}). This distribution assigns zero
probability to any token $v$ for which $q_i(v)\ge p_i(v)$. A token
can therefore have high probability under the target model and meet
the similarity threshold for continuation, yet have no chance of
being sampled from $r_i$. RRSD draws replacement candidates directly
from $p_i$ so that these tokens remain available for continuation.

At the rejected position $i$, RRSD draws each replacement candidate
$y \sim p_i$. Since the target model has already computed $p_i$ during
parallel decoding (Eq.~\eqref{eq:target_verification}), drawing these
candidates requires no additional target-model forward pass.
Fuzzy Speculative Decoding~\cite{holsman2025fuzzy} also samples from
the target distribution at a rejected position. RRSD then uses
First-Hit Selection to choose a candidate that meets the similarity
threshold.

\subsubsection{First-Hit Selection}
\label{sec:first_hit}

A single draw from $p_i$ may fail to meet the similarity threshold.
RRSD therefore allows up to $K$ independent draws and selects the
first candidate $y$ for which $\kappa(x_i,y)\ge\tau$. If none of the
draws qualifies, verification stops at position $i$.

For a rejected token $x_i$, let $\mathcal{B}_i(\tau)$ denote the set
of eligible replacements:
\begin{equation}
\label{eq:codebook_neighborhood}
\mathcal{B}_i(\tau)
= \{v \in \mathcal{V} \mid \kappa(x_i,v) \ge \tau\}.
\end{equation}
A single draw from $p_i$ falls in this set with probability
$m_i = \sum_{v \in \mathcal{B}_i(\tau)} p_i(v)$.

Once $x_i$ has been rejected, verification can continue if at least
one replacement draw falls in $\mathcal{B}_i(\tau)$. A single draw
misses this set with probability $1-m_i$. Since the draws are
independent, all $K$ draws miss it with probability $(1-m_i)^K$.
The probability of continuation is therefore
\begin{equation}
\label{eq:rrsd_gate_probability}
\Pr(\text{continue} \mid x_i \text{ rejected})
= 1-(1-m_i)^K.
\end{equation}

Each draw is independent, so earlier misses do not affect the
distribution of the first eligible draw. Conditional on continuation,
the probability of selecting token $v$ is
\begin{equation}
\label{eq:rrsd_first_hit_dist}
\Pr(y=v \mid \text{continue})
= \frac{p_i(v)}{m_i}\,\mathbf{1}\{v\in\mathcal{B}_i(\tau)\}.
\end{equation}
The trial budget $K$ thus controls the probability of continuation,
while the relative probabilities of eligible replacements are
determined by $p_i$.

\subsubsection{State Update and Adaptive Continuation}
\label{sec:state_update_ac}

At the end of a verification pass, RRSD prepares the committed prefix
and any uncommitted suffix for the next pass (Alg.~\ref{alg:sd_rrsd}(b)).

\paragraph{State Update (Prefix).}
When RRSD replaces $x_i$ with $y$, cached keys and values from position
$i$ onward still reflect the original draft. RRSD recomputes the affected
entries in the committed prefix so the next pass conditions on the
tokens actually emitted.

\paragraph{Adaptive Continuation (Suffix).}
Let $k$ denote the first uncommitted draft position. Following
SJD-PAC~\cite{kang2026sjdpac}, RRSD uses the remaining draft tokens
$x_{k:L}$ and their proposal and target distributions to prepare
draft tokens $x'$ and proposal distributions $q'$ for the next pass:
\begin{equation}
\label{eq:adaptive_continuation}
(x',q') \gets \textsc{AC}(x_{k:L},q_{k:L},p_{k:L}).
\end{equation}

%% file: figures/rrsd_overview.tex
\begin{figure}[t]
\centering
\includegraphics[width=\linewidth]{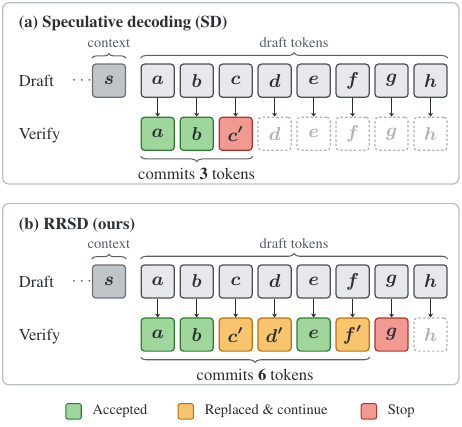}
\caption{\textbf{Committing tokens beyond the first rejection.}
Both methods verify the same draft in a single target-model forward
pass. (a) Standard speculative decoding replaces $c$ with $c'$ and
stops, committing three tokens. (b) RRSD continues after replacing
$c$, $d$, and $f$ with similar tokens. It commits six tokens before
stopping at $g$.}
\label{fig:rrsd_overview}
\end{figure}

%% file: tables/table1.tex
\begin{table*}[t]
\centering
\caption{\textbf{Self-speculative decoding on MS-COCO 5k and PartiPrompts.}
MAL denotes mean acceptance length and Spd denotes wall-clock speedup
over standard AR decoding. For each generator and benchmark, the highest
MAL and Spd are bolded and the second-highest values are underlined.
AS denotes Aesthetic Score and IR denotes ImageReward.}
\label{tab:main}
\footnotesize
\setlength{\tabcolsep}{3.2pt}
\begin{tabular}{ll cccccc cccccc}
\toprule
& & \multicolumn{6}{c}{MS-COCO 5k} & \multicolumn{6}{c}{PartiPrompts} \\
\cmidrule(lr){3-8} \cmidrule(lr){9-14}

& & \multicolumn{2}{c}{Efficiency} & \multicolumn{4}{c}{Image quality}
  & \multicolumn{2}{c}{Efficiency} & \multicolumn{4}{c}{Image quality} \\
\cmidrule(lr){3-4} \cmidrule(lr){5-8} \cmidrule(lr){9-10} \cmidrule(lr){11-14}
Gen. & Method & MAL$\uparrow$ & Spd$\uparrow$ & CLIP$\uparrow$ & HPS$\uparrow$ & AS$\uparrow$ & IR$\uparrow$
 & MAL$\uparrow$ & Spd$\uparrow$ & CLIP$\uparrow$ & HPS$\uparrow$ & AS$\uparrow$ & IR$\uparrow$ \\
\midrule
\multirow{8}{*}{\shortstack[l]{Lumina\\mGPT}} & AR & 1.00 & 1.00$\times$ & 31.29 & .2870 & 6.13 & .752 & 1.00 & 1.00$\times$ & 32.13 & .2905 & 6.15 & .955 \\
 & SJD & 2.22 & 2.00$\times$ & 31.31 & .2847 & 6.13 & .724 & 2.28 & 2.00$\times$ & 32.08 & .2883 & 6.16 & .924 \\
 & SCD & 4.15 & 2.50$\times$ & 31.42 & .2879 & 6.13 & .753 & 4.31 & 2.69$\times$ & 32.21 & .2910 & 6.15 & .952 \\
 & SJD-PAC & 4.40 & 3.13$\times$ & 31.34 & .2859 & 6.14 & .741 & 4.54 & 3.21$\times$ & 32.13 & .2894 & 6.17 & .942 \\
 & GSD & 3.27 & 2.46$\times$ & 31.26 & .2839 & 6.12 & .709 & 3.37 & 2.69$\times$ & 31.94 & .2865 & 6.15 & .900 \\
 & CSD & 2.66 & 2.16$\times$ & 31.25 & .2831 & 6.13 & .713 & 2.76 & 2.42$\times$ & 31.99 & .2871 & 6.16 & .912 \\
 & PJD & \underline{7.86} & \underline{3.53$\times$} & 31.16 & .2773 & 6.10 & .653 & \underline{7.95} & \underline{3.53$\times$} & 31.91 & .2814 & 6.11 & .871 \\
 & \textbf{RRSD} & \textbf{10.55} & \textbf{6.25$\times$} & 31.20 & .2776 & 6.15 & .652 & \textbf{10.93} & \textbf{6.73$\times$} & 31.97 & .2817 & 6.16 & .852 \\
\midrule
\multirow{8}{*}{\shortstack[l]{LlamaGen\\XL\\Stage 2}} & AR & 1.00 & 1.00$\times$ & 28.31 & .2304 & 5.76 & $-$.266 & 1.00 & 1.00$\times$ & 28.21 & .2259 & 5.57 & $-$.394 \\
 & SJD & 1.63 & 1.67$\times$ & 28.31 & .2303 & 5.75 & $-$.245 & 1.69 & 1.74$\times$ & 28.10 & .2232 & 5.49 & $-$.452 \\
 & SCD & 1.98 & 1.46$\times$ & 28.27 & .2304 & 5.74 & $-$.257 & 2.06 & 1.56$\times$ & 28.23 & .2247 & 5.51 & $-$.427 \\
 & SJD-PAC & 2.15 & 2.41$\times$ & 28.27 & .2316 & 5.77 & $-$.247 & 2.21 & 2.55$\times$ & 28.25 & .2243 & 5.52 & $-$.424 \\
 & GSD & 2.19 & 2.19$\times$ & 28.29 & .2305 & 5.75 & $-$.244 & 2.23 & 2.31$\times$ & 28.30 & .2256 & 5.53 & $-$.413 \\
 & CSD & 1.73 & 1.76$\times$ & 28.31 & .2305 & 5.75 & $-$.251 & 1.80 & 1.91$\times$ & 28.21 & .2250 & 5.51 & $-$.421 \\
 & PJD & \underline{4.65} & \underline{5.19$\times$} & 28.28 & .2305 & 5.75 & $-$.266 & \underline{4.69} & \underline{5.56$\times$} & 28.25 & .2261 & 5.56 & $-$.399 \\
 & \textbf{RRSD} & \textbf{5.23} & \textbf{6.06$\times$} & 28.43 & .2315 & 5.82 & $-$.186 & \textbf{5.26} & \textbf{6.73$\times$} & 28.35 & .2280 & 5.59 & $-$.314 \\
\bottomrule
\end{tabular}
\end{table*}

%% file: tables/table2.tex
\begin{table}[t]
\centering
\caption{\textbf{Draft-based speculative decoding on MS-COCO 5k.}
(a) LlamaGen-XL Stage 2 and (b) Anole-7B use their corresponding CNet
draft models from LANTERN~\cite{jang2025lantern}.
AS denotes Aesthetic score, and IR denotes ImageReward.}
\label{tab:draft_based}
\footnotesize
\setlength{\tabcolsep}{2.5pt}
\renewcommand{\arraystretch}{1.12}
\begin{tabular*}{\linewidth}{@{\extracolsep{\fill}}lrrrrrr@{}}
\toprule
& \multicolumn{2}{c}{Efficiency} & \multicolumn{4}{c}{Image quality} \\
\cmidrule(lr){2-3} \cmidrule(lr){4-7}
Method & MAL$\uparrow$ & Spd$\uparrow$ & CLIP$\uparrow$ & HPS$\uparrow$ & AS$\uparrow$ & IR$\uparrow$ \\
\midrule
\multicolumn{7}{@{}l}{\textbf{(a) LlamaGen-XL Stage 2}} \\
\addlinespace[2pt]
AR & 1.00 & 1.00$\times$ & 27.83 & .2249 & 5.78 & $-$.387 \\
LANTERN & 2.44 & \textbf{1.73$\times$} & 27.50 & .1983 & 5.27 & $-$.760 \\
LANTERN++ & \underline{2.84} & \underline{1.65$\times$} & 27.84 & .2228 & 5.71 & $-$.427 \\
COOL-SD & 2.74 & 1.54$\times$ & 27.79 & .2239 & 5.74 & $-$.413 \\
\textbf{RRSD} & \textbf{3.06} & \underline{1.65$\times$} & 28.01 & .2192 & 5.66 & $-$.429 \\
\midrule
\multicolumn{7}{@{}l}{\textbf{(b) Anole-7B}} \\
\addlinespace[2pt]
AR & 1.00 & 1.00$\times$ & 30.82 & .2359 & 5.15 & $-$.021 \\
LANTERN & 1.85 & 1.14$\times$ & 30.43 & .2289 & 5.06 & $-$.172 \\
LANTERN++ & \underline{3.34} & \underline{1.75$\times$} & 30.26 & .2257 & 5.08 & $-$.178 \\
COOL-SD & 3.12 & 1.56$\times$ & 30.40 & .2284 & 5.11 & $-$.115 \\
\textbf{RRSD} & \textbf{3.71} & \textbf{1.81$\times$} & 30.28 & .2234 & 5.09 & $-$.200 \\
\bottomrule
\end{tabular*}
\end{table}

%% file: tables/table3.tex
\begin{table}[t]
\centering
\caption{\textbf{RRSD ablations on LlamaGen-XL with self-speculative decoding.}
The reference configuration from Table~\ref{tab:main} samples
replacements from the target distribution and uses First-Hit Selection
with a trial budget of $K=32$ and a similarity threshold of $\tau=0.7$.
Each ablation changes only the indicated setting. The residual row
samples replacements from the residual distribution.}
\label{tab:ablation}
\footnotesize
\setlength{\tabcolsep}{1.4pt}
\renewcommand{\arraystretch}{1.12}
\begin{tabular*}{\linewidth}{@{\extracolsep{\fill}}lrrrrr@{}}
\toprule
Setting & MAL$\uparrow$ & CLIP$\uparrow$ & HPS$\uparrow$ & AS$\uparrow$ & IR$\uparrow$ \\
\midrule
\textbf{RRSD (reference)} & 5.24 & 27.67 & .2328 & 5.82 & $-$.200 \\
\midrule
\multicolumn{6}{@{}l}{\textit{First-Hit Selection (Trial Budget $K$)}} \\
$K=1$ & 2.55 & 27.60 & .2318 & 5.75 & $-$.230 \\
$K=4$ & 3.36 & 27.75 & .2324 & 5.77 & $-$.211 \\
$K=16$ & 4.58 & 27.86 & .2321 & 5.77 & $-$.153 \\
$K=64$ & 5.84 & 27.59 & .2335 & 5.83 & $-$.146 \\
\midrule
\multicolumn{6}{@{}l}{\textit{Relaxed Continuation}} \\
$\tau=0.5$ & 7.39 & 27.50 & .2294 & 5.86 & $-$.228 \\
$\tau=0.6$ & 6.47 & 27.47 & .2316 & 5.81 & $-$.150 \\
$\tau=0.8$ & 4.11 & 28.05 & .2338 & 5.78 & $-$.217 \\
$\tau=0.9$ & 2.31 & 27.40 & .2300 & 5.69 & $-$.244 \\
\midrule
\multicolumn{6}{@{}l}{\textit{Target Resampling}} \\
Residual & 3.86 & 27.75 & .2319 & 5.75 & $-$.208 \\
\bottomrule
\end{tabular*}
\end{table}

%% file: tables/table4.tex
\begin{table}[t]
\centering
\caption{\textbf{Proximity to the target distribution} (LlamaGen-XL, MS-COCO 5k,
Table~\ref{tab:main} images). AR decoding defines the target and serves as the reference:
TF-NLL $\Delta$ is relative to AR, and $\mathrm{FID}_{\mathrm{AR}}$ and precision/recall are
measured against an independent AR run (different seed). The AR row compares two AR runs
(noise level); values closer to it indicate closer proximity.}
\label{tab:distribution}
\footnotesize
\setlength{\tabcolsep}{3pt}
\renewcommand{\arraystretch}{1.12}
\begin{tabular*}{\linewidth}{@{\extracolsep{\fill}}lrrcc@{}}
\toprule
Method & TF-NLL ($\Delta$) & $\mathrm{FID}_{\mathrm{AR}}$ & Prec. & Rec. \\
\midrule
AR (reference) & 4.155 & 11.87 & .702 & .714 \\
\midrule
SJD & 4.175 (+0.020) & 11.77 & .718 & .713 \\
SCD & 4.131 ($-$0.024) & 11.97 & .719 & .712 \\
SJD-PAC & 4.196 (+0.041) & 11.95 & .704 & .719 \\
GSD & 4.437 (+0.282) & 11.86 & .710 & .710 \\
CSD & 4.190 (+0.035) & 11.77 & .716 & .720 \\
PJD & 4.621 (+0.466) & 12.24 & .722 & .712 \\
\textbf{RRSD} & 5.269 (+1.114) & 12.95 & .698 & .715 \\
\bottomrule
\end{tabular*}
\end{table}

%% file: sec/4_experiments.tex
\section{Experiments}
\label{sec:experiments}

\subsection{Experimental Setup}
\label{sec:experimental_setup}

\paragraph{Decoding Setups.}
We evaluate RRSD in two settings, with standard autoregressive
decoding as a baseline in both.

\textbf{Self-speculative decoding.}
The target model generates its own proposals. We evaluate
Lumina-mGPT~7B~\cite{liu2025luminamgpt} and LlamaGen-XL
Stage~II~\cite{sun2024llamagen}, comparing RRSD with
SJD~\cite{teng2025sjd}, SCD~\cite{so2026scd},
SJD-PAC~\cite{kang2026sjdpac}, GSD~\cite{so_gsd},
CSD~\cite{wang_csd}, and PJD~\cite{liao_pjd}.

\textbf{Draft-based speculative decoding.}
We pair LlamaGen-XL Stage~II and Anole-7B~\cite{chern2024anole}
with their respective CNet drafters from LANTERN~\cite{jang2025lantern}.
We compare RRSD with LANTERN, LANTERN++~\cite{park2025lanternpp},
and COOL-SD~\cite{li_coolsd}.

\paragraph{Datasets and Benchmarks.}
We evaluate self-speculative decoding on MS-COCO 5k, using one caption
from each of the 5,000 images in the 2017 validation set~\cite{lin_coco},
and on all 1,632 prompts in PartiPrompts~\cite{yu_parti}. We use the same
MS-COCO 5k captions for the draft-based comparison. For each generator
within each decoding setup, we use the same prompts and random seed
across methods and hold the temperature, top-$k$, and classifier-free
guidance scale~\cite{ho_cfg} fixed.

\paragraph{Evaluation Metrics.}
Standard speculative decoding preserves the target distribution and
therefore the expected image quality of AR decoding. Relaxed decoding
can change how often different images are generated, even when those
images are equally plausible responses to the same prompt. We therefore
evaluate whether faster decoding still produces visually appealing
images that match the prompt.

We measure decoding efficiency using mean acceptance length (MAL)
and wall-clock speedup (Spd). MAL measures the number of image tokens
emitted per target-model forward pass. Spd measures wall-clock speedup relative
to standard AR decoding using mean generation time per image.
To assess image quality and prompt alignment, we report CLIP score~\cite{radford_clip},
Human Preference Score v2.1 (HPS)~\cite{wu_hpsv2}, Aesthetic Score
(AS)~\cite{schuhmann_laion5b,schuhmann_aesthetic_v2}, and ImageReward
(IR)~\cite{xu_imagereward}.

\paragraph{Proximity to the Target Distribution.}
Two decoders can achieve similar average quality scores while sampling
different images. We therefore also examine how closely each decoder
follows standard AR sampling (Table~\ref{tab:distribution}). At the
token level, we report teacher-forced negative log-likelihood under
the target model and its difference from the AR baseline. At the image
level, we compute $\mathrm{FID}_{\mathrm{AR}}$~\cite{heusel_fid} against
an independent set of AR images generated from the same prompts with
a different seed. We measure precision (Prec.) and recall (Rec.) in image feature space
using the same AR reference~\cite{kynkaanniemi_prdc}. Precision is the fraction of generated
samples that fall within the estimated support of the AR reference.
Recall is the fraction of AR reference samples that fall within the
estimated support of the generated samples.

\input{figures/rrsd_qualitative}

\subsection{Quantitative Analysis}
\label{sec:quantitative_analysis}

We analyze the quantitative performance of RRSD across training-free self-speculation (Table~\ref{tab:main}), draft-based speculation (Table~\ref{tab:draft_based}), component ablations (Table~\ref{tab:ablation}), and distributional sampling diagnostics (Table~\ref{tab:distribution}).

\paragraph{Self-Speculative Decoding.}
RRSD achieves the highest mean acceptance length among the methods
in Table~\ref{tab:main} on both generators and both benchmarks.
On MS-COCO 5k, RRSD emits 10.55 tokens per target-model pass on
Lumina-mGPT and 5.23 on LlamaGen-XL, compared with 7.86 and 4.65
for PJD, the next-highest baseline on each model. Relative to AR
decoding, RRSD achieves speedups of $6.25\times$ on MS-COCO and
$6.73\times$ on PartiPrompts for Lumina-mGPT. The corresponding
speedups for LlamaGen-XL are $6.06\times$ and $6.73\times$.
The image quality results differ by generator. On LlamaGen-XL, RRSD
scores above standard AR decoding on all four quality metrics on both
benchmarks. On Lumina-mGPT, its CLIP and Aesthetic scores remain
close to AR, while HPS and ImageReward are lower.

\paragraph{Draft-Based Speculative Decoding.}
With an auxiliary CNet drafter, RRSD achieves the highest MAL on
both generators (Table~\ref{tab:draft_based}). On MS-COCO 5k, it
emits 3.06 tokens per target-model pass on LlamaGen-XL and 3.71
on Anole-7B, compared with 2.84 and 3.34 for LANTERN++.
The corresponding wall-clock speedups over AR are $1.65\times$
and $1.81\times$. On LlamaGen-XL, RRSD improves the CLIP score
from 27.83 to 28.01 relative to AR. On both generators, its HPS
and ImageReward scores are lower than those of AR.

\paragraph{Ablation Studies.}
Table~\ref{tab:ablation} shows two ways to increase the number of tokens
RRSD commits per pass on LlamaGen-XL. First, lowering the similarity
threshold admits a wider set of replacements: MAL rises from 2.31 at
$\tau=0.9$ to 7.39 at $\tau=0.5$. A stricter threshold does not
consistently improve image quality. Among the thresholds tested, both
CLIP and HPS are highest at $\tau=0.8$.

Second, even at a fixed threshold, the decoder can find eligible
replacements more often by changing where it samples or how many draws
it allows. At $\tau=0.7$ and $K=32$, sampling from the target
distribution yields a MAL of 5.24, compared with 3.86 for residual
resampling. This gain is consistent with target resampling making
eligible tokens available that the residual distribution excludes.
With the same threshold and target distribution, increasing the trial
budget from $K=1$ to $K=64$ raises MAL from 2.55 to 5.84.

\paragraph{Proximity to the Target Distribution.}
We examine whether relaxing exact sampling can accelerate generation
while preserving downstream image quality. On LlamaGen-XL with
MS-COCO 5k, the target model assigns lower log probabilities on
average to tokens generated by RRSD: teacher-forced NLL rises from
4.155 for AR to 5.269 for RRSD (Table~\ref{tab:distribution}).
At the image level, $\mathrm{FID}_{\mathrm{AR}}$ rises from 11.87
between independent AR runs to 12.95 for RRSD, while precision and
recall remain close to the AR reference. Despite these changes in
sampling behavior, RRSD achieves a $6.06\times$ speedup over AR
in this setting and scores higher on all four image quality metrics
(Table~\ref{tab:main}).

\paragraph{Qualitative Comparisons.}
Figure~\ref{fig:qualitative} presents qualitative comparisons across
the generators and speculative decoding methods used in our experiments.
Within each panel, images are generated from the same prompt and seed,
allowing us to compare how closely each output follows the text prompt
and how similar its composition, color, and texture are to those of
the corresponding AR output.

%% file: figures/rrsd_qualitative.tex
\begin{figure*}[t]
    \centering
    \includegraphics[width=\textwidth]{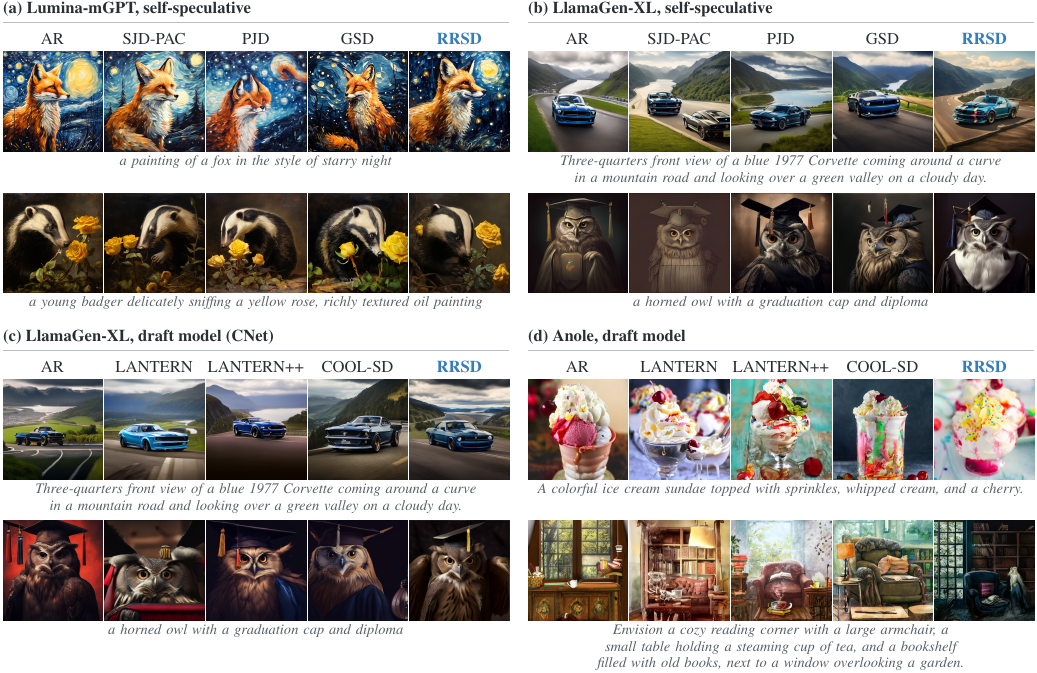}
    \caption{\textbf{Qualitative comparison of AR and speculative decoding.}
    Each row shows images generated by different decoding methods from the
    same text prompt. Reading across a row shows how the methods vary in
    composition, color, and texture while responding to the same prompt.}
    \label{fig:qualitative}
\end{figure*}

%% file: sec/5_conclusion.tex
\section{Conclusion}
\label{sec:conclusion}

We introduced Relaxed Resampling Speculative Decoding (RRSD) for
autoregressive image generation. After a rejection, RRSD samples a
replacement from the target distribution and uses codebook similarity
to decide whether to continue verification in the same forward pass.
In self-speculative decoding on LlamaGen-XL and Lumina-mGPT, RRSD
accelerates generation while maintaining prompt alignment and aesthetic
quality comparable to standard AR decoding. On LlamaGen-XL, the target
model assigns lower likelihood to the tokens generated by RRSD, yet
the resulting images score higher across all four quality metrics.
This result illustrates why we evaluate relaxed decoding in terms of
both sampling behavior and downstream image quality: a decoder can
depart from exact AR sampling and still generate high-quality images
at lower latency.

%% file: sec/appendix_implementation.tex
\section{Implementation Details}
\label{app:implementation_details}

\subsection{Autoregressive generator configurations}
Table~\ref{tab:generators} lists the autoregressive generator (AR) configurations for self-speculative decoding (self-SD) and draft-based speculative decoding (draft-SD). In each setup, the same target checkpoint, prompt set, sampling settings, and per-prompt seed are used.

\begin{center}
\captionsetup{hypcap=false}
\captionof{table}{Generator and codebook settings. \textit{Pixels} gives the decoded image resolution. \textit{Codes} gives the number of visual tokens, excluding structural delimiters. \textit{Codebook} is vocabulary size \(\times\) embedding dimension.}
\label{tab:generators}
\small
\setlength{\tabcolsep}{4pt}
\begin{tabularx}{\linewidth}{@{}Y l r r r r r r r@{}}
\toprule
Generator & Decoding setup & Pixels & Codes & Codebook & CFG & Top-\(k\) & Top-\(p\) & \(T\) \\
\midrule
LlamaGen-XL Stage II~\cite{sun2024llamagen} & Self-SD & $512^2$ & 1,024 & \(16{,}384\times 8\) & 7.5 & 1,000 & 1.0 & 1.0 \\
                     & Draft-SD & $512^2$ & 1,024 & \(16{,}384\times 8\) & 3.0 & 2,000 & 1.0 & 1.0 \\
Lumina-mGPT 7B~\cite{liu2025luminamgpt} & Self-SD & $768^2$ & 2,304 & \(8{,}192\times 256\) & 3.0 & 2,000 & -- & 1.0 \\
Anole-7B~\cite{chern2024anole} & Draft-SD & $512^2$ & 1,024 & \(8{,}192\times 256\) & 3.0 & 2,000 & 1.0 & 1.0 \\
GLM-Image~\cite{zai2026glmimage} & Self-SD & $1,024^2$ & 1,280 & \(16{,}384\times 2{,}048\) & -- & -- & 0.75 & 0.9 \\
Janus-Pro-7B~\cite{chen_januspro} & Self-SD & $384^2$ & 576 & \(16{,}384\times 8\) & 5.0 & -- & 1.0 & 1.0 \\
\bottomrule
\end{tabularx}
\end{center}

\subsection{Speculative decoding configurations}
We use official implementations where available, otherwise we port them to the other generators. Below, we report the detailed configurations for two main experiments: self-SD and draft-SD.

\subsubsection{Self-speculative decoding}
\label{app:self_settings}
Table~\ref{tab:self_settings_grouped} summarizes the settings by method and generator used in this study. In the Main paper, we adopt self-SD methods only on LlamaGen-XL Stage II and Lumina-mGPT 7B due to page limitation. In this Supplementary Material, we add GLM-Image, Anole-7B, and Janus-Pro-7B.

\begin{center}
\begin{minipage}{\linewidth}
\small
\setlength{\tabcolsep}{4pt}
\renewcommand{\arraystretch}{1.2}
\begin{minipage}[t]{.30\linewidth}
\vspace{0pt}\raggedright
\textbf{(a) SJD~\cite{teng2025sjd}}\par\vspace{4pt}
\begin{tabular*}{\linewidth}{@{\extracolsep{\fill}}lc@{}}
\toprule
Generator & $W$ \\
\midrule
All generators & 16 \\
\bottomrule
\end{tabular*}
\end{minipage}
\hfill
\begin{minipage}[t]{.32\linewidth}
\vspace{0pt}\raggedright
\textbf{(b) SCD~\cite{so2026scd}}\par\vspace{4pt}
\begin{tabularx}{\linewidth}{@{}Ycc@{}}
\toprule
Generator & $W$ & Variant \\
\midrule
All generators & 64 & $\pi_{\mathrm{MC}}$ \\
\bottomrule
\end{tabularx}
\end{minipage}
\hfill
\begin{minipage}[t]{.32\linewidth}
\vspace{0pt}\raggedright
\textbf{(c) CSD~\cite{wang_csd}}\par\vspace{4pt}
\begin{tabularx}{\linewidth}{@{}Yccc@{}}
\toprule
Generator & $W$ & $\lambda$ & $\delta$ \\
\midrule
All generators & 16 & 0.5 & 0.35 \\
\bottomrule
\end{tabularx}
\end{minipage}
\par\vspace{16pt}
\begin{minipage}[t]{.48\linewidth}
\vspace{0pt}\raggedright
\textbf{(d) SJD-PAC~\cite{kang2026sjdpac}}\par\vspace{4pt}
\begin{tabularx}{\linewidth}{@{}Yccc@{}}
\toprule
Generator & $W$ & \shortstack{Tree\\width} & \shortstack{Tree\\depth} \\
\midrule
All generators & 64 & 4 & 3 \\
\bottomrule
\end{tabularx}
\end{minipage}
\hfill
\begin{minipage}[t]{.48\linewidth}
\vspace{0pt}\raggedright
\textbf{(e) GSD~\cite{so_gsd}}\par\vspace{4pt}
\begin{tabularx}{\linewidth}{@{}Yccc@{}}
\toprule
Generator & $W$ & Rank entries & \shortstack{Probability\\threshold} \\
\midrule
All generators & 16 & $\leq14$ & 0.15 \\
\bottomrule
\end{tabularx}
\end{minipage}
\par\vspace{16pt}
\begin{minipage}[t]{.48\linewidth}
\vspace{0pt}\raggedright
\textbf{(f) PJD~\cite{liao_pjd}}\par\vspace{4pt}
\begin{tabularx}{\linewidth}{@{}Ycc@{}}
\toprule
Generator & $W$ & $c$ \\
\midrule
LlamaGen-XL & 8 & 8 \\
Anole-7B & 8 & 8 \\
GLM-Image & 8 & 8 \\
Lumina-mGPT 7B & 8 & 9 \\
Janus-Pro-7B & 8 & 4 \\
\bottomrule
\end{tabularx}
\end{minipage}
\hfill
\begin{minipage}[t]{.48\linewidth}
\vspace{0pt}\raggedright
\textbf{(g) RRSD}\par\vspace{4pt}
\begin{tabularx}{\linewidth}{@{}Yccc@{}}
\toprule
Generator & $W$ & $\tau$ & $K$ \\
\midrule
LlamaGen-XL & 64 & 0.70 & 32 \\
Lumina-mGPT 7B & 64 & 0.70 & 8 \\
Anole-7B & 64 & 0.80 & 8 \\
GLM-Image & 32 & 0.20 & 8 \\
Janus-Pro-7B & 32 & 0.70 & 32 \\
\bottomrule
\end{tabularx}
\end{minipage}
\par\vspace{6pt}
\captionsetup{hypcap=false}
\captionof{table}{\textbf{Self-speculative decoding settings.} Panels (a)--(e) use the same listed parameters for all five generators; panels (f)--(g) give generator-specific values. LlamaGen-XL denotes the Stage~II model. For PJD on LlamaGen-XL, Lumina-mGPT, and Janus-Pro, the $c$ values follow the original paper~\cite{liao_pjd}. For RRSD, $W$ is the decoding window size, $\tau$ is the similarity threshold, and $K$ is the replacement sampling budget.}
\label{tab:self_settings_grouped}
\end{minipage}
\end{center}

\subsubsection{Draft-based speculative decoding}
\label{app:draft_settings}
Main-paper Table~2 uses the released CNet drafters from LANTERN for generators including LlamaGen-XL Stage~II and Anole-7B. Both generator settings use CFG scale 3.0, sampling top-$k=2{,}000$, top-$p=1$, and temperature 1.
For draft-SD methods' configurations, we list configurations in Table~\ref{tab:draft_settings_grouped}.

\begin{center}
\begin{minipage}{\linewidth}
\small
\setlength{\tabcolsep}{5pt}
\renewcommand{\arraystretch}{1.2}
\begin{minipage}[t]{.48\linewidth}
\vspace{0pt}\raggedright
\textbf{(a) LANTERN~\cite{jang2025lantern}}\par\vspace{4pt}
\begin{tabularx}{\linewidth}{@{}Ycc@{}}
\toprule
Generator & $k$ & $\delta$ \\
\midrule
LlamaGen-XL & 1,000 & 0.4 \\
Anole-7B & 100 & 0.5 \\
\bottomrule
\end{tabularx}
\end{minipage}
\hfill
\begin{minipage}[t]{.48\linewidth}
\vspace{0pt}\raggedright
\textbf{(b) LANTERN++~\cite{park2025lanternpp}}\par\vspace{4pt}
\begin{tabularx}{\linewidth}{@{}Ycc@{}}
\toprule
Generator & $k$ & $\lambda$ \\
\midrule
LlamaGen-XL & 10 & 3 \\
Anole-7B & 10 & 3 \\
\bottomrule
\end{tabularx}
\end{minipage}
\par\vspace{16pt}
\begin{minipage}[t]{.48\linewidth}
\vspace{0pt}\raggedright
\textbf{(c) COOL-SD~\cite{li_coolsd}}\par\vspace{4pt}
\begin{tabularx}{\linewidth}{@{}Yccc@{}}
\toprule
Generator & $\delta$ & $\nu$ & $L$ \\
\midrule
LlamaGen-XL & 1.1 & 0.7 & 5 \\
Anole-7B & 1.1 & 0.7 & 5 \\
\bottomrule
\end{tabularx}
\end{minipage}
\hfill
\begin{minipage}[t]{.48\linewidth}
\vspace{0pt}\raggedright
\textbf{(d) RRSD}\par\vspace{4pt}
\begin{tabularx}{\linewidth}{@{}Ycc@{}}
\toprule
Generator & $\tau$ & $K$ \\
\midrule
LlamaGen-XL & 0.70 & 4 \\
Anole-7B & 0.70 & 4 \\
\bottomrule
\end{tabularx}
\end{minipage}
\par\vspace{6pt}
\captionsetup{hypcap=false}
\captionof{table}{\textbf{Draft-based speculative decoding settings.} LlamaGen-XL denotes the Stage~II model. LANTERN uses a dynamic tree with a 60-token budget including the root, depth 4, and branching top-$k=10$. LANTERN++, COOL-SD, and RRSD use the same 58-node static tree, including the root, with maximum depth 5.}
\label{tab:draft_settings_grouped}
\end{minipage}
\end{center}

\subsection{Hardware and measurement}
We conduct experiments on NVIDIA A100 and H100 GPUs.
We use both GPU types to evaluate mean acceptance length (MAL)
and image quality. The latency measurements use H100 GPUs.

Following prior work, the main-paper experiments use native
implementations based on PyTorch and Hugging Face Transformers.
Our native reference environment uses Python 3.10.12,
PyTorch 2.5.1 (CUDA 12.4), and Transformers 4.45.2.
In this supplementary material, we additionally evaluate
our vLLM-based implementation served through vLLM-Omni.
The serving environment uses Python 3.12.13, PyTorch 2.14.0 (CUDA 13.0),
Transformers 5.22.0, vLLM 0.34.0, and vLLM-Omni 0.34 (development version).

\subsection{vLLM integration}
To evaluate serving latency and throughput, we integrate the autoregressive
generators and speculative decoding methods into vLLM and serve them through
vLLM-Omni. We compare standard AR and speculative decoding at multiple
concurrency levels, using the same prompts and backend within each comparison.
We measure request latency and token throughput until the complete image-token
sequence is generated, excluding image rendering time.
Table~\ref{tab:omni_throughput} reports throughput and speedup across
concurrency levels, and Table~\ref{tab:omni_vs_hf} compares vLLM-Omni
with the native PyTorch implementation.

%% file: sec/appendix_interchangeability.tex
\section{Visual Token Interchangeability}
\label{app:visual_token_interchangeability}

\paragraph{Interchangeable visual tokens.}

LANTERN~\cite{jang2025lantern} showed that exchanging nearby visual
codes can preserve recognizable image content. It uses this observation
to increase a draft token's acceptance probability by pooling probability
mass from nearby codes. RRSD instead uses nearby codes as replacement
candidates: when a draft token is rejected, it samples a similar token
to replace it and continues decoding within the same pass.
Section~\ref{app:lantern_rrsd} compares these two approaches.

\paragraph{Token substitution study.}
Figure~\ref{fig:target_rrsd} compares native AR decoding, blockwise
substitution, and RRSD across generators and similarity thresholds.
The generators are LlamaGen-XL Stage II~\cite{sun2024llamagen},
Lumina-mGPT~\cite{liu2025luminamgpt}, and GLM-Image~\cite{zai2026glmimage}.
For each generator, the methods use the same prompt and seed.
We examine whether replacing visual tokens with similar codes during
generation preserves semantic content and visual quality, and how
this behavior varies across generators. Blockwise substitution provides
a simple test of similarity-based replacement during AR generation.
It generates 16 tokens with native AR decoding, replaces eligible
tokens, and uses the edited block as context for the next one.
For each token, a replacement is sampled from the target distribution
restricted to other visual codes whose embedding cosine similarity
exceeds $\tau$, and renormalized over this set. We use the full target
distribution without top-$k$ or top-$p$ truncation. If no eligible
code exists, the original token is retained. RRSD applies the same
idea within speculative decoding: after a draft token is rejected,
it seeks a similar replacement and continues verification within
the same pass when one is found.

In the examples shown, replacing tokens with similar codes often
preserves the main subject and semantic content while retaining much
of the visual quality, although composition, lighting, and fine details
can change. The generators differ in their sensitivity to the cosine
similarity threshold. For RRSD, lowering $\tau$ increases the number
of replacements on LlamaGen-XL and Lumina-mGPT, whereas GLM-Image
makes few replacements across the tested thresholds and none at the
highest ones. The visual effect of replacement also varies across
generators: Lumina-mGPT shows more pronounced quality degradation
under RRSD at the lowest thresholds. These observations support
visual token interchangeability, while showing that the same
similarity threshold can produce different replacement rates and
visual outcomes across generators.

\clearpage
\begin{landscape}
\begin{center}
\includegraphics[width=\linewidth,height=\dimexpr\textheight-2.5cm\relax,keepaspectratio]{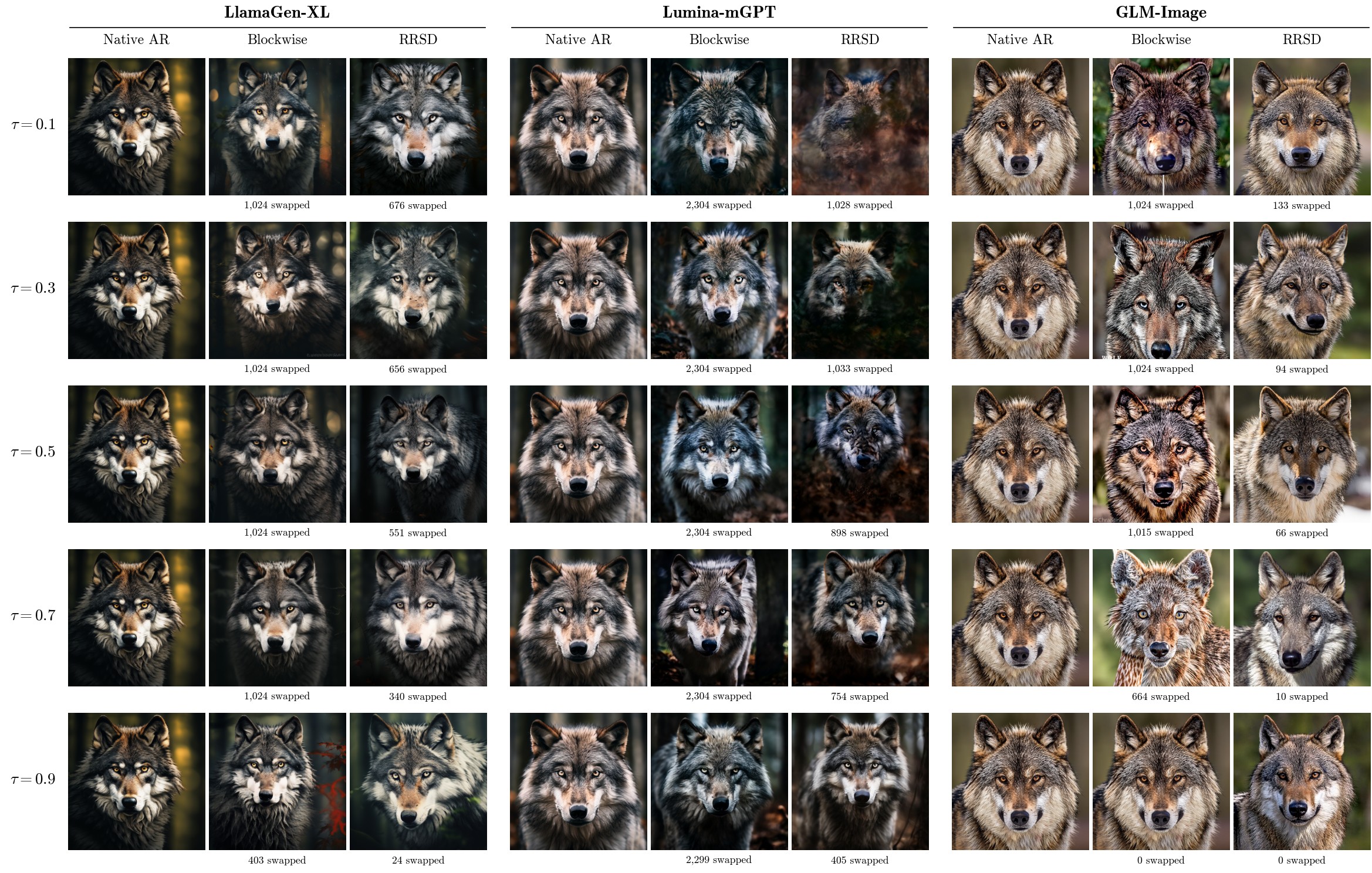}
\captionof{figure}{Effect of visual token substitution across generators and
similarity thresholds $\tau$.
\emph{Native AR} provides the reference images.
\emph{Blockwise} replaces eligible tokens with similar codes after
each block of 16 AR-generated tokens, whereas \emph{RRSD} replaces
rejected draft tokens and continues verification within the same pass.
RRSD uses $W=32$ and $K=16$.
\emph{Swapped} counts positions where the committed code differs
from the code it replaces.
The counts cover 1,024 visual tokens for LlamaGen-XL and the final
grid of GLM-Image, and 2,304 for Lumina-mGPT.}
\label{fig:target_rrsd}
\end{center}
\end{landscape}

%% file: sec/appendix_algorithms.tex
\section{Design Rationale and Algorithm Details}
\label{app:algorithms}

This section first explains the design choices behind RRSD. It then compares
how LANTERN and RRSD exploit token interchangeability and follows a shared
draft block through SJD, SJD-PAC and RRSD.

\paragraph{Common notation.}
\label{app:alg_notation}
We use the notation of the main paper. The committed prefix is $s$. A pass
receives draft tokens $x_{1:L}$ and, for each position $i$, the proposal
distribution $q_i$ from which $x_i$ was drawn. One target forward pass
(\textsc{ParallelDecoding}) returns
$p_i(\cdot)=P_\theta(\cdot\mid s,x_{<i})$ for $i=1,\ldots,L+1$. Every $p_i$
is conditioned on the draft prefix $x_{<i}$. The acceptance probability and
the residual distribution are
\begin{equation}
\label{eq:app_alg_accept}
\alpha_i=\min\!\left(1,\frac{p_i(x_i)}{q_i(x_i)}\right),\qquad
r_i(v)=\frac{[p_i(v)-q_i(v)]_+}{\sum_{w}[p_i(w)-q_i(w)]_+}.
\end{equation}
The function $\kappa$ is the cosine similarity between codebook embeddings,
and the eligible replacements for a rejected token $x_i$ are
$\mathcal{B}_i(\tau)=\{v:\kappa(x_i,v)\ge\tau\}$. \emph{Commit} means that a
token becomes part of the output. A token that is only \emph{carried} is a
draft for the next pass and is verified again there. We call the test
$\kappa(x_i,y)\ge\tau$ for a candidate $y$ the \emph{similarity gate}.

\input{sec/appendix_rrsd_motivation}

\subsection{Exploiting Token Interchangeability: LANTERN and RRSD}
\label{app:lantern_rrsd}

LANTERN~\cite{jang2025lantern} and RRSD both build on the interchangeability
of visual tokens (Section~\ref{app:visual_token_interchangeability}). They
use neighboring visual tokens for different decisions: LANTERN relaxes
acceptance of the proposed token, whereas RRSD selects a replacement after
rejection. Standard speculative
decoding~\cite{leviathan_speculative} accepts a draft token $x_i$ with
probability
\begin{equation}
\label{eq:standard-acceptance}
\min\!\left(1,\frac{p_i(x_i)}{q_i(x_i)}\right).
\end{equation}
LANTERN relaxes this test.\footnote{LANTERN uses the opposite symbols, with
$p$ for the draft and $q$ for the target.} It pools target mass over a
neighborhood $\mathcal{N}_{k,\delta}(x_i)$ selected from the $k$ nearest
codes, including $x_i$ itself, subject to a total variation budget $\delta$.
It accepts $x_i$ with probability
\begin{equation}
\label{eq:lantern-acceptance}
\min\!\left(1,\frac{\sum_{v\in\mathcal{N}_{k,\delta}(x_i)}p_i(v)}{q_i(x_i)}\right).
\end{equation}
The pooled mass can make a draft acceptable even when its own target
probability is low. After a rejection, LANTERN commits a draw from the
residual constructed from its relaxed target distribution and ends the pass.

RRSD keeps the standard test of Eq.~\eqref{eq:standard-acceptance}.
Interchangeability enters only after a rejection. RRSD draws up to $K$
candidates from $p_i$. If a candidate satisfies the similarity threshold,
RRSD commits the first qualifying draw and continues verification using the
predictions already computed in the same pass.
Section~\ref{app:motivations} explains these choices.
Table~\ref{tab:app_lantern_rrsd} summarizes the two approaches.

\begin{table}[!htbp]
\centering
\small
\renewcommand{\arraystretch}{1.2}
\begin{tabularx}{\linewidth}{@{}>{\raggedright\arraybackslash}p{0.26\linewidth}YY@{}}
\toprule
 & LANTERN & RRSD \\
\midrule
Where interchangeability enters & Inside the acceptance test & After a rejection \\
Acceptance test & Relaxed test with pooled neighbor mass & Standard test \\
At a rejected position & Residual correction based on the relaxed target distribution & First qualifying target draw; residual or deferred correction if none qualifies \\
Later positions in the same pass & Not committed & Verification continues if a replacement qualifies \\
\bottomrule
\end{tabularx}
\caption{\textbf{How LANTERN and RRSD exploit token interchangeability.}}
\label{tab:app_lantern_rrsd}
\end{table}

LANTERN uses token interchangeability to extend the accepted prefix before
a rejection. RRSD uses it after rejection to continue committing tokens
from predictions already computed in the same pass.

\subsection{Algorithm Details: SJD, SJD-PAC and RRSD}
\label{app:alg_pass}
\providecommand{\rrsdhl}[1]{\colorbox{black!10}{#1}}
The main paper describes the core pipeline of RRSD. Here, we build up
its design ideas incrementally by presenting SJD, SJD-PAC and RRSD
in that order. We begin with SJD's verification and next-draft preparation
steps, then introduce Adaptive Continuation from SJD-PAC, and finally
show how RRSD changes the handling of rejected proposals. This order
lets each comparison isolate a change: how SJD-PAC prepares the next
draft, and how RRSD extends token commitment within the current pass.
Algorithms~\ref{alg:app_sjd}--\ref{alg:app_rrsd} describe one pass of each
method. Shaded lines highlight the changes relative to the preceding
algorithm.
\label{app:alg_blocks}

\paragraph{SJD.}
SJD~\cite{teng2025sjd} evaluates a window of $L$ draft tokens with
one target forward pass, which returns the distributions
$p_1,\ldots,p_{L+1}$ (Algorithm~\ref{alg:app_sjd}).
It checks the drafts from left to right using the acceptance
probability $\alpha_i$ in Eq.~\eqref{eq:app_alg_accept} and commits
each accepted draft. At the first rejection, it commits a draw
from the residual $r_i$ (Eq.~\eqref{eq:app_alg_accept}) and stops
committing tokens from the current draft. Acceptance and residual resampling together recover
the target distribution~\cite{leviathan_speculative}.
If all $L$ drafts are accepted, SJD commits one additional token
drawn from $p_{L+1}$.

The predictions after the first rejection are used to prepare
the next draft. SJD samples new tokens from these distributions
without verifying the remaining draft tokens. It carries the
newly sampled tokens into the next pass and initializes additional
positions to restore the window length $L$.

\begin{algorithm}[!htbp]
\caption{SJD~\cite{teng2025sjd}: exact verification; the tail is redrawn as the next draft.}
\label{alg:app_sjd}
\small
\begin{algorithmic}[1]
\Require prefix $s$; drafts $x_{1:L}$ and proposals $q_{1:L}$ from the previous pass
\State $p_{1:L+1}\gets\Call{ParallelDecoding}{s,x_{1:L}}$;\ $k\gets L+1$
\For{$i=1,\ldots,L$}
  \State $u\sim\mathcal{U}(0,1)$
  \If{$u<\alpha_i$}
    \State \textbf{commit} $x_i$
  \Else
    \State \textbf{commit} $z\sim r_i$;\ $k\gets i+1$;\ \textbf{break}
  \EndIf
\EndFor
\State \textbf{if} no rejection: \textbf{commit} $z\sim p_{L+1}$
\For{$j=k,\ldots,L$} \Comment{carry: redraw the tail}
  \State $x'_j\sim p_j$;\ $q'_j\gets p_j$
\EndFor
\State refill the window with newly initialized tokens
\end{algorithmic}
\end{algorithm}

\paragraph{SJD-PAC.}
We focus on Adaptive Continuation in
SJD-PAC~\cite{kang2026sjdpac}, which changes how the next draft
is prepared while preserving SJD's token commitment rule
(Algorithm~\ref{alg:app_pac}). At the first rejection, the decoder
commits a residual draw and stops committing tokens from the current
draft. Unlike SJD, Adaptive Continuation also applies the acceptance
test to the remaining draft positions using the predictions already
computed in the same forward pass. It keeps each draft token that
passes and replaces each rejected token with a draw from the residual
distribution. This preserves drafts that pass verification instead of
redrawing the entire suffix.

These retained and resampled tokens form the next draft; they are not
committed in the current pass. They are verified again under the
updated prefix before commitment, so the procedure preserves exact
sampling under standard speculative verification. SJD-PAC also
introduces proactive drafting with tree-structured candidates.
Here, we describe its Adaptive Continuation component, which RRSD
uses to prepare the next draft.
Section~\ref{app:self_settings} lists the settings of the SJD-PAC baseline.

\begin{algorithm}[!htbp]
\caption{SJD-PAC~\cite{kang2026sjdpac}: exact verification; the tail is verified and kept as the next draft. Shaded lines differ from SJD.}
\label{alg:app_pac}
\small
\begin{algorithmic}[1]
\Require prefix $s$; drafts $x_{1:L}$ and proposals $q_{1:L}$ from the previous pass
\State $p_{1:L+1}\gets\Call{ParallelDecoding}{s,x_{1:L}}$;\ $k\gets L+1$
\For{$i=1,\ldots,L$}
  \State $u\sim\mathcal{U}(0,1)$
  \If{$u<\alpha_i$}
    \State \textbf{commit} $x_i$
  \Else
    \State \textbf{commit} $z\sim r_i$;\ $k\gets i+1$;\ \textbf{break}
  \EndIf
\EndFor
\State \textbf{if} no rejection: \textbf{commit} $z\sim p_{L+1}$
\For{$j=k,\ldots,L$} \Comment{carry: Adaptive Continuation}
  \State \rrsdhl{$u\sim\mathcal{U}(0,1)$}
  \State \rrsdhl{$x'_j\gets x_j$ \textbf{if} $u<\alpha_j$ \textbf{else} $x'_j\sim r_j$};\ $q'_j\gets p_j$
\EndFor
\State refill the window with newly initialized tokens
\end{algorithmic}
\end{algorithm}

\paragraph{RRSD.}
RRSD retains Adaptive Continuation to prepare the next draft,
but changes how rejected proposals are handled in the current pass
(Algorithm~\ref{alg:app_rrsd}). Relaxed Continuation allows the decoder
to commit a replacement and continue verifying later positions using
predictions already computed in the same pass. At a rejected position $i$,
Target Resampling draws $K$ independent candidates from $p_i$
(line~\ref{line:rrsd_draw}). \textsc{FirstHit} returns the first candidate
$y$ in sampling order with $\kappa(x_i,y)\ge\tau$, or $\bot$ if none
qualifies (line~\ref{line:rrsd_firsthit}). If a candidate qualifies, RRSD
commits it and continues verification (line~\ref{line:rrsd_continue}).

If no candidate qualifies and the pass has not committed a replacement yet,
RRSD commits a residual draw as SJD-PAC does
(line~\ref{line:rrsd_residual}). If a replacement has already been committed,
RRSD leaves the position uncommitted and ends the pass
(line~\ref{line:rrsd_defer}), which is the deferred correction of Q1.
After verification ends, Adaptive Continuation prepares the next draft
from the uncommitted suffix, starting at position $k$.
Section~\ref{app:motivations} explains why candidates come from the target,
why there are $K$ of them, and why verification continues.

RRSD does not guarantee exact sampling from the target distribution.
It draws replacements from the target rather than from the residual,
and subsequent positions are verified using distributions conditioned
on the original draft prefix. Before the next pass, RRSD performs
\textbf{State Update} to make the cached keys and values consistent
with the tokens actually committed.

In Table~\ref{tab:app_worked_example}, RRSD commits
$a,b,c',d',e,f'$, but the cached keys and values were computed
from the original draft $a,b,c,d,e,f$.
The cache for $a,b$ remains valid. From position 3 onward,
however, it no longer represents the committed prefix.
Even though $e$ is unchanged, its cached state was computed
with $c,d$ rather than $c',d'$ in its context.
RRSD therefore discards the cache from the first replaced position
(line~\ref{line:rrsd_update}) and feeds $c',d',e,f'$ again together
with the next draft. These tokens are already committed and are
not sampled again; the next forward pass recomputes their cached
states while evaluating the new draft. This lengthens the input
of the next pass but requires no separate target forward pass.

\begin{algorithm}[!t]
\caption{RRSD (ours): a similar replacement is committed and verification continues in the same pass. Shaded lines differ from SJD-PAC.}
\label{alg:app_rrsd}
\small
\begin{algorithmic}[1]
\Require prefix $s$; drafts $x_{1:L}$ and proposals $q_{1:L}$ from the previous pass; threshold $\tau$; trial budget $K$
\State $p_{1:L+1}\gets\Call{ParallelDecoding}{s,x_{1:L}}$
\State $k\gets L+1$;\ \rrsdhl{$\mathit{relaxed}\gets\mathrm{false}$}
\For{$i=1,\ldots,L$}
  \State $u\sim\mathcal{U}(0,1)$
  \If{$u<\alpha_i$}
    \State \textbf{commit} $x_i$
  \Else
    \State \rrsdhl{$y_i^{(1)},\ldots,y_i^{(K)}\overset{\mathrm{i.i.d.}}{\sim}p_i$}\label{line:rrsd_draw} \Comment{Target Resampling}
    \State \rrsdhl{$y\gets\Call{FirstHit}{x_i,(y_i^{(1)},\ldots,y_i^{(K)}),\tau}$}\label{line:rrsd_firsthit} \Comment{First-Hit Selection}
    \If{\rrsdhl{$y\neq\bot$}}\label{line:rrsd_continue} \Comment{Relaxed Continuation}
      \State \rrsdhl{\textbf{commit} $y$;\ $\mathit{relaxed}\gets\mathrm{true}$}
    \ElsIf{\rrsdhl{not $\mathit{relaxed}$}}\label{line:rrsd_residual}
      \State \textbf{commit} $z\sim r_i$;\ $k\gets i+1$;\ \textbf{break}
    \Else \Comment{deferred correction}
      \State \rrsdhl{$k\gets i$;\ \textbf{break}}\label{line:rrsd_defer}
    \EndIf
  \EndIf
\EndFor
\State \textbf{if} the loop did not break: \textbf{commit} $z\sim p_{L+1}$
\If{\rrsdhl{$\mathit{relaxed}$}}\label{line:rrsd_update} \Comment{State Update}
  \State \rrsdhl{drop cached keys and values from the first replaced position}
\EndIf
\For{$j=k,\ldots,L$} \Comment{carry: Adaptive Continuation}
  \State $u\sim\mathcal{U}(0,1)$
  \State $x'_j\gets x_j$ \textbf{if} $u<\alpha_j$ \textbf{else} $x'_j\sim r_j$;\ $q'_j\gets p_j$
\EndFor
\State refill the window with newly initialized tokens
\end{algorithmic}
\end{algorithm}

\paragraph{Algorithm walkthrough.}
\label{app:alg_example}
To make the differences between
Algorithms~\ref{alg:app_sjd}--\ref{alg:app_rrsd} easy to see, we walk one
draft block of eight tokens through SJD, SJD-PAC and RRSD
(Table~\ref{tab:app_worked_example}). To isolate the decoding rule, the three
methods receive the same draft, the same distributions $p_{1:8}$ and the
same uniform draws for their initial acceptance tests: $a$, $b$, $e$ and
$h$ pass, and $c$, $d$, $f$ and $g$ fail. RRSD applies its similarity gate
only at the failed positions. The candidate draws contain qualifying
replacements at $c$, $d$ and $f$, but none at $g$.

Both SJD and SJD-PAC end token commitment at position 3, committing
$a$, $b$ and the residual draw $c^{\ast}$. They differ in how they prepare
the next draft. SJD redraws every remaining draft from the distributions
of this pass, including $e$ and $h$, which would pass the acceptance test.
SJD-PAC instead keeps $e$ and $h$ and redraws only $d$, $f$ and $g$ from
their residuals. It preserves $e$ and $h$ for the next pass but still
commits no token after position 3.

RRSD replaces $c$ with a qualifying candidate $c'$ and continues.
It replaces $d$ and $f$ with $d'$ and $f'$ and accepts $e$.
At position 7, none of the $K$ sampled candidates qualifies.
Because replacements were already committed in this pass, RRSD defers
position 7 and ends the pass with six committed tokens. In the illustrated
carry outcome, it carries $g^{\ast}$ and $h$ into the next draft. The next
pass feeds $c',d',e,f'$ again together with that draft to update the cache.

After each pass, the carried suffix becomes the beginning of the next
draft window. Newly initialized tokens fill the remaining positions to
restore the window length $L$. In Table~\ref{tab:app_worked_example},
RRSD carries two tokens and adds six new tokens for the eight-token window.
Its carry tests use fresh uniform draws, independently of the earlier
verification tests. The table shows one realization in which $g$ is
resampled and $h$ is retained.

\begin{table}[!htbp]
\centering
\small
\setlength{\tabcolsep}{3pt}
\renewcommand{\arraystretch}{1.25}
\newcommand{\cm}[1]{{\boldmath #1}}
\newcommand{\cy}[1]{\textcolor{black!45}{#1}}
\resizebox{\linewidth}{!}{\begin{tabular}{@{}l cccccccc c l@{}}
\toprule
 & 1 & 2 & 3 & 4 & 5 & 6 & 7 & 8 & Committed & Carried to the next pass \\
\midrule
Draft $x_{1:8}$ & $a$ & $b$ & $c$ & $d$ & $e$ & $f$ & $g$ & $h$ & & \\
Acceptance test $u<\alpha_i$ & pass & pass & fail & fail & pass & fail & fail & pass & & \\
Similarity gate $\kappa\ge\tau$ & -- & -- & pass & pass & -- & pass & fail & -- & & \\
\midrule
SJD & \cm{$a$} & \cm{$b$} & \cm{$c^{\ast}$} & \cy{$\tilde d$} & \cy{$\tilde e$} & \cy{$\tilde f$} & \cy{$\tilde g$} & \cy{$\tilde h$} & 3 & $\tilde d,\tilde e,\tilde f,\tilde g,\tilde h$ and 3 new tokens \\
SJD-PAC & \cm{$a$} & \cm{$b$} & \cm{$c^{\ast}$} & \cy{$d^{\ast}$} & \cy{$e$} & \cy{$f^{\ast}$} & \cy{$g^{\ast}$} & \cy{$h$} & 3 & $d^{\ast},e,f^{\ast},g^{\ast},h$ and 3 new tokens \\
RRSD & \cm{$a$} & \cm{$b$} & \cm{$c'$} & \cm{$d'$} & \cm{$e$} & \cm{$f'$} & \cy{$g^{\ast}$} & \cy{$h$} & 6 & $g^{\ast},h$ and 6 new tokens \\
\bottomrule
\end{tabular}}
\caption{\textbf{One pass on the same draft block.}
Bold tokens are committed in the current pass; gray tokens form
part of the next draft and are verified in the next pass.
$v^{\ast}$ denotes a residual draw from $r_i$, $\tilde v$ a draw
from $p_i$, and $v'$ a replacement satisfying
$\kappa(v,v')\ge\tau$.
In the similarity-gate row, ``pass'' means that at least one of
the $K$ sampled candidates qualifies, ``fail'' means that none
qualifies, and ``--'' indicates that the gate is not evaluated.}
\label{tab:app_worked_example}
\end{table}

\paragraph{Draft-based speculation.}
To apply RRSD to draft-based decoding, we replace Jacobi draft
preparation with the CNet drafter released by
LANTERN~\cite{jang2025lantern}. The auxiliary drafter generates
a new draft tree for each pass, so Adaptive Continuation and
Jacobi-window initialization and refill are not used.
We retain Target Resampling, First-Hit Selection, and Relaxed
Continuation, and use the same 58-node static tree as our
LANTERN++ baseline~\cite{park2025lanternpp}.

The target evaluates the draft tree in one forward pass.
At each node, the drafted children
are verified in rank order with the standard rule for multiple drafted
candidates. RRSD applies \textsc{FirstHit} only after every sibling is
rejected, with the highest-ranked sibling as the rejected token. If it finds
a replacement, verification continues into the subtree of that sibling,
whose rows were computed with the sibling in the prefix. Otherwise the pass
ends as in Algorithm~\ref{alg:app_rrsd}.

%% file: sec/appendix_rrsd_motivation.tex
\subsection{Design Rationale}
\label{app:motivations}

RRSD uses visual token interchangeability to avoid discarding verification
work. After a rejection, it draws replacement candidates from the target
distribution and looks for one whose codebook embedding is similar to that
of the rejected draft token. Three design choices follow
from this goal: \textbf{Relaxed Continuation} with deferred correction (Q1),
\textbf{Target Resampling} of replacement candidates instead of residual
correction (Q2), and \textbf{multiple candidate draws} (Q3). We explain each choice below.

\paragraph{Q1. Why continue after a rejection?}
One target forward pass computes the rows for every draft position. When
$x_i$ is rejected, SJD and SJD-PAC commit a residual token and end the pass.
The later rows $p_{i+1:L}$ then serve only to prepare the next draft, and
their positions are verified again by another forward pass, even when the
drafts there would have been accepted. These rows are conditioned on $x_i$.
RRSD uses codebook similarity to select replacements that may preserve
the visual role of the rejected token.
Section~\ref{app:visual_token_interchangeability} shows that substituting
nearby codes can preserve recognizable image content. RRSD therefore commits
a replacement $y\in\mathcal{B}_i(\tau)$ and continues to verify
$x_{i+1:L}$ with the rows of the same pass. The threshold $\tau$ controls
which replacements qualify for continuation. The continuation is an
approximation, since the rows remain conditioned on $x_i$
rather than on $y$.

Continuation ends at the first rejected position where no candidate lies in
$\mathcal{B}_i(\tau)$. The action at that position depends on whether the
pass has already committed a replacement. If it has not, $p_i$ is
conditioned on the committed prefix, and RRSD commits a residual token as
standard speculative decoding does. If it has, the committed prefix may
differ from the draft prefix used to compute $p_i$. In that case, the
residual formed from the precomputed distributions is not the correction
that exact decoding requires, because that correction uses the target
distribution under the committed prefix. RRSD therefore commits nothing at this position and ends
the pass. We call this \emph{deferred correction}: the decoder leaves the
position uncommitted and evaluates it again under the committed prefix in
the next pass.

\paragraph{Q2. Why draw replacements from the target rather than the residual?}
After a rejection, exact speculative decoding~\cite{leviathan_speculative}
commits a draw from the residual
$r_i\propto[p_i-q_i]_+$. The residual is designed to correct the probability
mass left after acceptance. It supplies only the target mass that acceptance
has not already emitted, and the target distribution is recovered only by
combining the two paths:
\begin{equation}
\label{eq:app_motivation_identity}
\min\bigl(p_i(v),q_i(v)\bigr)+(1-\beta_i)\,r_i(v)=p_i(v),
\qquad
\beta_i=\sum_{w}\min\bigl(p_i(w),q_i(w)\bigr).
\end{equation}
The residual removes every token with $p_i(v)\le q_i(v)$. A rejected token
satisfies $q_i(x_i)>p_i(x_i)$, so the residual never returns $x_i$, and it
also excludes any neighbor of $x_i$ that the proposal favors.
This can exclude visually similar candidates that could support continuation.
RRSD instead draws candidates from $p_i$, so every candidate has target support,
including $x_i$ and its neighbors, with weight proportional to its target
probability. Fuzzy Speculative Decoding~\cite{holsman2025fuzzy} likewise
samples from the target distribution after a rejection in language-model
decoding. Drawing from the target instead of the residual gives up exactness
at that position.

\paragraph{Q3. Why draw $K$ candidates?}
A single draw from $p_i$ lands in $\mathcal{B}_i(\tau)$ with probability
$m_i=\sum_{v\in\mathcal{B}_i(\tau)}p_i(v)$. Where the target places little
mass near $x_i$, a single draw often misses, and the pass ends even when
the neighborhood has nonzero target probability. With $K$ independent draws,
the continuation
probability becomes $1-(1-m_i)^K$, which increases with $K$ at a diminishing
rate. Among these candidates, RRSD uses First-Hit Selection and commits the
first draw that qualifies. Because the draws are
independent, the committed replacement follows $p_i$ restricted to
$\mathcal{B}_i(\tau)$ for every $K$. The budget $K$ therefore changes how often the pass continues.

%% file: sec/appendix_additional_experiments.tex
\section{Additional Experiments}
\label{app:additional_experiments}

We extend the main-paper evaluation to additional generators, decoding
windows, and serving loads. Beyond LlamaGen-XL and Lumina-mGPT, the
self-speculative comparison includes Anole-7B, Janus-Pro-7B, and GLM-Image.
The experiments use the vLLM-Omni implementation to examine image quality
across datasets, efficiency under concurrent requests, and the contribution
of individual RRSD components.

RRSD's relaxation parameters, $\tau$ and $K$, control which replacement
candidates qualify and how often continuation succeeds, providing a way to
balance decoding efficiency and image quality. The decoding window size
$W$, inherited from the underlying self-speculative decoder, controls how
many draft positions are evaluated together. We vary $W$ while keeping
$\tau$ and $K$ fixed within each generator to examine this additional
choice. In particular, a window that is effective for a single request
need not be the most efficient when multiple requests share the GPU.

\subsection{Image quality across generators}
Tables~\ref{tab:omni_coco} and~\ref{tab:omni_parti} report self-speculative
performance on MS-COCO and PartiPrompts, respectively. Alongside MAL and
single-request speedup, we report a broader set of image-quality metrics
than in the main paper. These include FID and IS on MS-COCO and PickScore
on both datasets, in addition to CLIP, HPS, Aesthetic Score, and ImageReward.
This comparison evaluates whether efficiency gains are accompanied by
changes in image quality across generators and datasets. The RRSD rows
also compare decoding windows at fixed relaxation parameters, so that
changes associated with $W$ can be examined separately from changes to
$\tau$ or $K$.

Tables~\ref{tab:omni_draft_coco} and~\ref{tab:omni_draft_parti} report the
corresponding draft-based comparisons on LlamaGen-XL and Anole-7B.
They evaluate the methods with auxiliary drafters under the vLLM-Omni
implementation.
Our vLLM-Omni implementation is not yet optimized for tree construction
and drafter execution. We therefore report MAL and image quality from
this implementation, with native PyTorch speedups from the main paper
provided for reference.
\clearpage
\input{tables/omni/tabA_coco5k}
\clearpage
\input{tables/omni/tabB_parti}
\clearpage
\input{tables/omni/tabC1_draft_coco5k}
\input{tables/omni/tabC2_draft_parti}
\clearpage

\subsection{Serving performance}
Table~\ref{tab:omni_throughput} reports token throughput and speedup over
AR at multiple concurrency levels on H100 GPUs. The preferred window
size changes with serving load: a larger window can improve efficiency
for a single request, while smaller windows can sustain higher throughput
when more requests run concurrently. A larger window evaluates more draft
positions in each pass and increases the work processed together across
requests. Thus, committing more tokens per pass does not by itself ensure
higher serving throughput. The window choice must also account for
per-pass cost, GPU memory capacity, and the parallel workload.

Table~\ref{tab:omni_vs_hf} compares the vLLM-Omni and native PyTorch
implementations at concurrency one with matched method options.
The differences in token throughput show why serving efficiency should
be measured on a serving backend rather than inferred from native
execution alone. The paired measurements show how backend execution changes realized
speed when the decoding options are held fixed.
\clearpage
\input{tables/omni/tabD1_throughput_self}
\clearpage
\input{tables/omni/tabE_omni_vs_hf}
\clearpage

\subsection{Ablation study}
\label{app:ablation}
Table~\ref{tab:omni_ablation} examines how RRSD components and sampling
parameters affect token commitment and image quality on LlamaGen-XL
using 1,000 MS-COCO prompts. We remove
Adaptive Continuation, Deferred Correction, or State Update individually.
These components prepare the next draft, postpone commitment after a
failed continuation, and refresh the affected prefix states, respectively
(Section~\ref{app:algorithms}). We also compare First-Hit Selection with
best-of-$K$, which selects the candidate with the highest similarity,
and compare target and residual candidate distributions. Finally, we vary
$K$, $\tau$, and $W$ while keeping the other settings fixed.

Removing Adaptive Continuation or replacing target sampling with residual
sampling reduces MAL. Increasing $K$ or $W$ increases MAL in this experiment,
but does not consistently improve image-quality scores. Lowering $\tau$
also increases MAL, while the lowest thresholds reduce several quality
scores. These results illustrate the trade-off between committing more
tokens per pass and preserving image quality.
\input{tables/omni/tabF_ablation}
\FloatBarrier

%% file: tables/omni/tabA_coco5k.tex
\begin{center}
\begin{adjustbox}{max totalsize={\linewidth}{.96\textheight}}
\begin{minipage}{\linewidth}
\centering
\captionof{table}{\textbf{Self-speculative decoding on MS-COCO 5k with vLLM-Omni.}
Reproduction of main-paper Table~1 on the vLLM-Omni runtime.
We additionally evaluate Anole-7B, Janus-Pro-7B, and GLM-Image.
MAL denotes mean acceptance length;
Spd$_{c=1}$ denotes wall-clock speedup over AR decoding of the same generator at concurrency 1 on one H100.
For each generator and efficiency metric, we select the best RRSD result
across window sizes and compare it with the baselines. The best and
second-best efficiency results are shown in bold and underlined, respectively.
AS denotes Aesthetic Score, IR ImageReward and Pick PickScore.
}
\label{tab:omni_coco}
\footnotesize
\setlength{\tabcolsep}{3.2pt}
\renewcommand{\arraystretch}{0.95}
\begin{adjustbox}{max width=\textwidth}
\begin{tabular}{lllccccccccc}
\toprule
& & & \multicolumn{2}{c}{Efficiency} & \multicolumn{7}{c}{Image quality} \\
\cmidrule(lr){4-5} \cmidrule(lr){6-12}
Gen. & Method & \shortstack{Extra\\settings} & MAL$\uparrow$ & Spd$_{c=1}\uparrow$ & FID$\downarrow$ & IS$\uparrow$ & CLIP$\uparrow$ & HPS$\uparrow$ & AS$\uparrow$ & IR$\uparrow$ & Pick$\uparrow$ \\
\midrule
\multirow{10}{*}{\shortstack[l]{LlamaGen\\XL\\Stage 2}} & AR & \setting{} & 1.00 & 1.00$\times$ & 54.60 & 18.39 & 28.36 & .2314 & 5.79 & $-$.238 & 20.63 \\
 & SJD ($W$\,16) & \setting{} & 1.61 & 1.25$\times$ & 58.79 & 17.75 & 28.30 & .2304 & 5.75 & $-$.269 & 20.60 \\
 & SCD ($W$\,64) & \setting{} & 1.94 & 1.42$\times$ & 58.75 & 17.24 & 28.29 & .2303 & 5.74 & $-$.256 & 20.60 \\
 & SJD-PAC ($W$\,64) & \setting{} & 2.14 & 1.01$\times$ & 54.95 & 18.21 & 28.29 & .2317 & 5.77 & $-$.235 & 20.61 \\
 & GSD ($W$\,16) & \setting{} & 2.18 & 1.59$\times$ & 56.94 & 18.24 & 28.34 & .2305 & 5.76 & $-$.245 & 20.62 \\
 & CSD ($W$\,16) & \setting{$\delta$\,0.35} & 1.70 & 1.32$\times$ & 58.31 & 18.17 & 28.32 & .2308 & 5.76 & $-$.246 & 20.62 \\
 & PJD & \setting{$c$\,8, $W$\,8} & \underline{4.24} & \underline{2.01$\times$} & 56.55 & 18.17 & 28.29 & .2299 & 5.75 & $-$.282 & 20.58 \\
\cmidrule(lr){2-12}
 & RRSD ($W$\,16) & \setting{$\tau$\,0.7, $K$\,32} & 4.32 & 2.71$\times$ & 53.61 & 19.54 & 28.34 & .2310 & 5.82 & $-$.192 & 20.70 \\
 & RRSD ($W$\,32) & \setting{$\tau$\,0.7, $K$\,32} & \textbf{5.46} & \textbf{3.18$\times$} & 53.05 & 19.89 & 28.36 & .2320 & 5.81 & $-$.177 & 20.71 \\
 & RRSD ($W$\,64) & \setting{$\tau$\,0.7, $K$\,32} & 5.19 & 3.12$\times$ & 52.89 & 19.58 & 28.39 & .2314 & 5.82 & $-$.196 & 20.70 \\
\midrule
\multirow{10}{*}{\shortstack[l]{Lumina\\mGPT}} & AR & \setting{} & 1.00 & 1.00$\times$ & 31.31 & 33.30 & 31.29 & .2856 & 6.15 & .743 & 22.25 \\
 & SJD ($W$\,16) & \setting{} & 2.20 & 1.83$\times$ & 31.03 & 33.17 & 31.34 & .2870 & 6.14 & .757 & 22.28 \\
 & SCD ($W$\,64) & \setting{} & 4.15 & 2.99$\times$ & 29.36 & 33.25 & 31.42 & .2877 & 6.13 & .767 & 22.33 \\
 & SJD-PAC ($W$\,64) & \setting{} & 4.36 & 2.20$\times$ & 31.48 & 32.42 & 31.32 & .2871 & 6.15 & .749 & 22.26 \\
 & GSD ($W$\,16) & \setting{} & 3.25 & 2.80$\times$ & 33.04 & 31.31 & 31.25 & .2835 & 6.14 & .698 & 22.14 \\
 & CSD ($W$\,16) & \setting{$\delta$\,0.35} & 2.65 & 2.21$\times$ & 32.46 & 31.88 & 31.25 & .2846 & 6.15 & .738 & 22.21 \\
 & PJD & \setting{$c$\,9, $W$\,8} & \underline{7.78} & \underline{3.36$\times$} & 32.54 & 31.38 & 31.09 & .2768 & 6.11 & .615 & 21.97 \\
\cmidrule(lr){2-12}
 & RRSD ($W$\,16) & \setting{$\tau$\,0.7, $K$\,8} & 5.11 & 3.99$\times$ & 41.88 & 27.68 & 30.96 & .2674 & 6.09 & .513 & 21.80 \\
 & RRSD ($W$\,32) & \setting{$\tau$\,0.7, $K$\,8} & 7.60 & 5.11$\times$ & 39.75 & 28.34 & 31.04 & .2721 & 6.12 & .564 & 21.90 \\
 & RRSD ($W$\,64) & \setting{$\tau$\,0.7, $K$\,8} & \textbf{10.76} & \textbf{6.44$\times$} & 37.55 & 29.87 & 31.17 & .2766 & 6.14 & .634 & 22.02 \\
\midrule
\multirow{10}{*}{\shortstack[l]{Anole\\7B}} & AR & \setting{} & 1.00 & 1.00$\times$ & 21.56 & 28.71 & 30.69 & .2346 & 5.15 & $-$.038 & 20.60 \\
 & SJD ($W$\,16) & \setting{} & 2.31 & 1.96$\times$ & 20.45 & 29.27 & 30.74 & .2362 & 5.17 & $-$.014 & 20.65 \\
 & SCD ($W$\,64) & \setting{} & 3.78 & 3.10$\times$ & 20.32 & 30.36 & 30.69 & .2358 & 5.17 & $-$.038 & 20.65 \\
 & SJD-PAC ($W$\,64) & \setting{} & 3.92 & 2.48$\times$ & 21.45 & 29.39 & 30.62 & .2358 & 5.18 & $-$.049 & 20.61 \\
 & GSD ($W$\,16) & \setting{} & 3.36 & 2.81$\times$ & 22.75 & 28.52 & 30.50 & .2326 & 5.14 & $-$.081 & 20.51 \\
 & CSD ($W$\,16) & \setting{$\delta$\,0.35} & 2.88 & 2.51$\times$ & 22.25 & 29.46 & 30.49 & .2327 & 5.15 & $-$.063 & 20.55 \\
 & PJD & \setting{$c$\,8, $W$\,8} & \underline{5.59} & \underline{3.40$\times$} & 25.58 & 26.66 & 30.12 & .2241 & 5.07 & $-$.176 & 20.28 \\
\cmidrule(lr){2-12}
 & RRSD ($W$\,16) & \setting{$\tau$\,0.8, $K$\,8} & 4.49 & 3.75$\times$ & 26.54 & 26.74 & 30.23 & .2267 & 5.11 & $-$.161 & 20.39 \\
 & RRSD ($W$\,32) & \setting{$\tau$\,0.8, $K$\,8} & 6.35 & 4.99$\times$ & 25.17 & 27.29 & 30.30 & .2290 & 5.12 & $-$.135 & 20.45 \\
 & RRSD ($W$\,64) & \setting{$\tau$\,0.8, $K$\,8} & \textbf{7.83} & \textbf{5.62$\times$} & 24.71 & 28.15 & 30.39 & .2303 & 5.13 & $-$.109 & 20.48 \\
\midrule
\multirow{10}{*}{\shortstack[l]{Janus\\Pro}} & AR & \setting{} & 1.00 & 1.00$\times$ & 29.13 & 33.18 & 31.77 & .2693 & 5.46 & .798 & 21.88 \\
 & SJD ($W$\,16) & \setting{} & 1.99 & 1.75$\times$ & 28.96 & 32.89 & 31.74 & .2695 & 5.46 & .806 & 21.89 \\
 & SCD ($W$\,64) & \setting{} & 2.51 & 1.97$\times$ & 29.16 & 33.18 & 31.74 & .2695 & 5.46 & .799 & 21.89 \\
 & SJD-PAC ($W$\,64) & \setting{} & 2.71 & 1.49$\times$ & 28.81 & 32.94 & 31.73 & .2692 & 5.46 & .802 & 21.88 \\
 & GSD ($W$\,16) & \setting{} & 2.95 & 2.51$\times$ & 29.42 & 32.97 & 31.75 & .2694 & 5.46 & .791 & 21.89 \\
 & CSD ($W$\,16) & \setting{$\delta$\,0.35} & 2.28 & 1.96$\times$ & 29.12 & 32.62 & 31.75 & .2690 & 5.46 & .797 & 21.88 \\
 & PJD & \setting{$c$\,4, $W$\,8} & \underline{4.50} & \underline{2.61$\times$} & 28.50 & 33.19 & 31.54 & .2640 & 5.44 & .730 & 21.70 \\
\cmidrule(lr){2-12}
 & RRSD ($W$\,16) & \setting{$\tau$\,0.7, $K$\,32} & 4.92 & 3.72$\times$ & 29.26 & 33.07 & 31.76 & .2687 & 5.45 & .809 & 21.87 \\
 & RRSD ($W$\,32) & \setting{$\tau$\,0.7, $K$\,32} & 7.04 & 5.27$\times$ & 29.02 & 33.64 & 31.77 & .2687 & 5.45 & .806 & 21.88 \\
 & RRSD ($W$\,64) & \setting{$\tau$\,0.7, $K$\,32} & \textbf{8.45} & \textbf{5.65$\times$} & 29.33 & 33.07 & 31.75 & .2686 & 5.45 & .805 & 21.87 \\
\midrule
\multirow{10}{*}{\shortstack[l]{GLM\\Image}} & AR & \setting{} & 1.00 & 1.00$\times$ & 34.79 & 36.43 & 30.91 & .3140 & 5.79 & 1.165 & 23.12 \\
 & SJD ($W$\,16) & \setting{} & 4.08 & 3.25$\times$ & 34.13 & 36.20 & 30.92 & .3135 & 5.80 & 1.157 & 23.10 \\
 & SCD ($W$\,64) & \setting{} & \underline{8.06} & \underline{5.84$\times$} & 34.33 & 35.79 & 30.90 & .3134 & 5.79 & 1.161 & 23.11 \\
 & SJD-PAC ($W$\,64) & \setting{} & 7.41 & 3.84$\times$ & 34.43 & 36.28 & 30.85 & .3144 & 5.80 & 1.156 & 23.08 \\
 & GSD ($W$\,16) & \setting{} & 4.77 & 3.59$\times$ & 34.28 & 36.92 & 30.93 & .3135 & 5.79 & 1.157 & 23.11 \\
 & CSD ($W$\,16) & \setting{$\delta$\,0.35} & 4.91 & 3.74$\times$ & 33.97 & 36.45 & 30.89 & .3133 & 5.78 & 1.162 & 23.08 \\
 & PJD & \setting{$c$\,8, $W$\,8} & 4.33 & 2.38$\times$ & 30.65 & 29.58 & 30.21 & .2793 & 5.64 & .629 & 21.58 \\
\cmidrule(lr){2-12}
 & RRSD ($W$\,16) & \setting{$\tau$\,0.2, $K$\,8} & 6.09 & 4.19$\times$ & 33.14 & 35.80 & 30.86 & .3111 & 5.74 & 1.159 & 23.02 \\
 & RRSD ($W$\,32) & \setting{$\tau$\,0.2, $K$\,8} & 9.44 & 6.27$\times$ & 33.71 & 35.64 & 30.85 & .3113 & 5.74 & 1.148 & 23.01 \\
 & RRSD ($W$\,64) & \setting{$\tau$\,0.2, $K$\,8} & \textbf{13.03} & \textbf{8.20$\times$} & 33.68 & 35.50 & 30.86 & .3113 & 5.73 & 1.159 & 23.00 \\
\bottomrule
\end{tabular}
\end{adjustbox}
\end{minipage}
\end{adjustbox}
\end{center}

%% file: tables/omni/tabB_parti.tex
\begin{center}
\begin{adjustbox}{max totalsize={\linewidth}{.94\textheight}}
\begin{minipage}{\linewidth}
\centering
\captionof{table}{\textbf{Self-speculative decoding on PartiPrompts with vLLM-Omni.}
FID and IS are not reported because PartiPrompts has no reference images.
Spd$_{c=1}$ denotes single-request speedup over AR, measured on H100 GPUs
using 128 prompts in PartiPrompts cohort.
For each generator and efficiency metric, we select the best RRSD result
across window sizes and compare it with the baselines. The best and
second-best efficiency results are shown in bold and underlined, respectively.}
\label{tab:omni_parti}
\footnotesize
\setlength{\tabcolsep}{3.2pt}
\renewcommand{\arraystretch}{0.95}
\begin{adjustbox}{max width=\textwidth}
\begin{tabular}{lllccccccc}
\toprule
& & & \multicolumn{2}{c}{Efficiency} & \multicolumn{5}{c}{Image quality} \\
\cmidrule(lr){4-5} \cmidrule(lr){6-10}
Gen. & Method & \shortstack{Extra\\settings} & MAL$\uparrow$ & Spd$_{c=1}\uparrow$ & CLIP$\uparrow$ & HPS$\uparrow$ & AS$\uparrow$ & IR$\uparrow$ & Pick$\uparrow$ \\
\midrule
\multirow{10}{*}{\shortstack[l]{LlamaGen\\XL\\Stage 2}} & AR & \setting{} & 1.00 & 1.00$\times$ & 28.32 & .2257 & 5.54 & $-$.394 & 20.57 \\
 & SJD ($W$\,16) & \setting{} & 1.66 & 1.27$\times$ & 28.12 & .2248 & 5.52 & $-$.438 & 20.53 \\
 & SCD ($W$\,64) & \setting{} & 2.01 & 1.46$\times$ & 28.25 & .2249 & 5.53 & $-$.390 & 20.54 \\
 & SJD-PAC ($W$\,64) & \setting{} & 2.21 & 1.02$\times$ & 28.16 & .2248 & 5.51 & $-$.391 & 20.53 \\
 & GSD ($W$\,16) & \setting{} & 2.23 & 1.66$\times$ & 28.20 & .2248 & 5.52 & $-$.403 & 20.55 \\
 & CSD ($W$\,16) & \setting{$\delta$\,0.35} & 1.77 & 1.33$\times$ & 28.24 & .2244 & 5.51 & $-$.410 & 20.55 \\
 & PJD & \setting{$c$\,8, $W$\,8} & \underline{4.27} & \underline{2.00$\times$} & 28.15 & .2227 & 5.52 & $-$.470 & 20.51 \\
\cmidrule(lr){2-10}
 & RRSD ($W$\,16) & \setting{$\tau$\,0.7, $K$\,32} & 4.34 & 2.88$\times$ & 28.26 & .2265 & 5.59 & $-$.361 & 20.63 \\
 & RRSD ($W$\,32) & \setting{$\tau$\,0.7, $K$\,32} & \textbf{5.46} & \textbf{3.57$\times$} & 28.23 & .2264 & 5.57 & $-$.358 & 20.63 \\
 & RRSD ($W$\,64) & \setting{$\tau$\,0.7, $K$\,32} & 5.20 & 3.18$\times$ & 28.26 & .2281 & 5.61 & $-$.334 & 20.66 \\
\midrule
\multirow{10}{*}{\shortstack[l]{Lumina\\mGPT}} & AR & \setting{} & 1.00 & 1.00$\times$ & 32.17 & .2890 & 6.17 & .945 & 22.51 \\
 & SJD ($W$\,16) & \setting{} & 2.25 & 1.87$\times$ & 32.20 & .2899 & 6.17 & .943 & 22.56 \\
 & SCD ($W$\,64) & \setting{} & 4.31 & 3.07$\times$ & 32.23 & .2914 & 6.17 & .966 & 22.58 \\
 & SJD-PAC ($W$\,64) & \setting{} & 4.52 & 2.40$\times$ & 32.09 & .2902 & 6.18 & .942 & 22.55 \\
 & GSD ($W$\,16) & \setting{} & 3.34 & 2.82$\times$ & 32.07 & .2872 & 6.16 & .918 & 22.47 \\
 & CSD ($W$\,16) & \setting{$\delta$\,0.35} & 2.76 & 2.29$\times$ & 32.08 & .2874 & 6.15 & .928 & 22.49 \\
 & PJD & \setting{$c$\,9, $W$\,8} & \underline{7.89} & \underline{3.63$\times$} & 31.94 & .2813 & 6.12 & .828 & 22.35 \\
\cmidrule(lr){2-10}
 & RRSD ($W$\,16) & \setting{$\tau$\,0.7, $K$\,8} & 5.24 & 3.92$\times$ & 31.70 & .2719 & 6.11 & .727 & 22.19 \\
 & RRSD ($W$\,32) & \setting{$\tau$\,0.7, $K$\,8} & 7.82 & 5.51$\times$ & 31.80 & .2762 & 6.14 & .773 & 22.27 \\
 & RRSD ($W$\,64) & \setting{$\tau$\,0.7, $K$\,8} & \textbf{11.17} & \textbf{6.96$\times$} & 31.97 & .2807 & 6.16 & .823 & 22.36 \\
\midrule
\multirow{10}{*}{\shortstack[l]{Anole\\7B}} & AR & \setting{} & 1.00 & 1.00$\times$ & 31.23 & .2368 & 5.21 & .112 & 20.82 \\
 & SJD ($W$\,16) & \setting{} & 2.34 & 1.98$\times$ & 31.10 & .2361 & 5.21 & .044 & 20.78 \\
 & SCD ($W$\,64) & \setting{} & 3.94 & 2.96$\times$ & 31.11 & .2377 & 5.23 & .088 & 20.82 \\
 & SJD-PAC ($W$\,64) & \setting{} & 3.96 & 2.39$\times$ & 31.05 & .2369 & 5.23 & .051 & 20.76 \\
 & GSD ($W$\,16) & \setting{} & 3.38 & 2.81$\times$ & 30.97 & .2343 & 5.21 & .023 & 20.69 \\
 & CSD ($W$\,16) & \setting{$\delta$\,0.35} & 2.95 & 2.46$\times$ & 31.04 & .2351 & 5.22 & .021 & 20.76 \\
 & PJD & \setting{$c$\,8, $W$\,8} & \underline{5.63} & \underline{3.40$\times$} & 30.59 & .2278 & 5.13 & $-$.063 & 20.52 \\
\cmidrule(lr){2-10}
 & RRSD ($W$\,16) & \setting{$\tau$\,0.8, $K$\,8} & 4.50 & 3.59$\times$ & 30.57 & .2290 & 5.18 & $-$.083 & 20.59 \\
 & RRSD ($W$\,32) & \setting{$\tau$\,0.8, $K$\,8} & 6.42 & 4.86$\times$ & 30.75 & .2315 & 5.20 & $-$.048 & 20.66 \\
 & RRSD ($W$\,64) & \setting{$\tau$\,0.8, $K$\,8} & \textbf{8.05} & \textbf{5.55$\times$} & 30.70 & .2322 & 5.22 & $-$.049 & 20.65 \\
\midrule
\multirow{10}{*}{\shortstack[l]{Janus\\Pro}} & AR & \setting{} & 1.00 & 1.00$\times$ & 32.01 & .2593 & 5.55 & .596 & 21.72 \\
 & SJD ($W$\,16) & \setting{} & 2.08 & 1.75$\times$ & 31.96 & .2598 & 5.57 & .620 & 21.73 \\
 & SCD ($W$\,64) & \setting{} & 2.65 & 2.08$\times$ & 31.92 & .2597 & 5.56 & .616 & 21.73 \\
 & SJD-PAC ($W$\,64) & \setting{} & 2.86 & 1.71$\times$ & 31.91 & .2594 & 5.56 & .619 & 21.74 \\
 & GSD ($W$\,16) & \setting{} & 3.13 & 2.57$\times$ & 31.97 & .2603 & 5.56 & .618 & 21.76 \\
 & CSD ($W$\,16) & \setting{$\delta$\,0.35} & 2.42 & 2.06$\times$ & 31.95 & .2590 & 5.54 & .607 & 21.73 \\
 & PJD & \setting{$c$\,4, $W$\,8} & \underline{4.58} & \underline{2.64$\times$} & 31.71 & .2523 & 5.51 & .528 & 21.55 \\
\cmidrule(lr){2-10}
 & RRSD ($W$\,16) & \setting{$\tau$\,0.7, $K$\,32} & 5.08 & 3.78$\times$ & 31.93 & .2591 & 5.55 & .612 & 21.72 \\
 & RRSD ($W$\,32) & \setting{$\tau$\,0.7, $K$\,32} & 7.37 & 5.49$\times$ & 31.98 & .2594 & 5.55 & .636 & 21.74 \\
 & RRSD ($W$\,64) & \setting{$\tau$\,0.7, $K$\,32} & \textbf{9.07} & \textbf{6.04$\times$} & 31.99 & .2595 & 5.54 & .622 & 21.75 \\
\midrule
\multirow{10}{*}{\shortstack[l]{GLM\\Image}} & AR & \setting{} & 1.00 & 1.00$\times$ & 31.97 & .3137 & 5.87 & 1.188 & 22.96 \\
 & SJD ($W$\,16) & \setting{} & 4.06 & 3.02$\times$ & 32.01 & .3145 & 5.86 & 1.213 & 22.96 \\
 & SCD ($W$\,64) & \setting{} & \underline{7.86} & \underline{5.32$\times$} & 32.02 & .3143 & 5.87 & 1.186 & 22.96 \\
 & SJD-PAC ($W$\,64) & \setting{} & 7.35 & 3.69$\times$ & 31.95 & .3151 & 5.90 & 1.205 & 22.97 \\
 & GSD ($W$\,16) & \setting{} & 4.74 & 3.43$\times$ & 32.05 & .3138 & 5.86 & 1.194 & 22.97 \\
 & CSD ($W$\,16) & \setting{$\delta$\,0.35} & 4.85 & 3.56$\times$ & 32.05 & .3143 & 5.86 & 1.206 & 22.96 \\
 & PJD & \setting{$c$\,8, $W$\,8} & 4.34 & 2.31$\times$ & 31.31 & .2843 & 5.71 & .791 & 21.77 \\
\cmidrule(lr){2-10}
 & RRSD ($W$\,16) & \setting{$\tau$\,0.2, $K$\,8} & 6.02 & 4.00$\times$ & 31.96 & .3102 & 5.79 & 1.170 & 22.80 \\
 & RRSD ($W$\,32) & \setting{$\tau$\,0.2, $K$\,8} & 9.29 & 5.96$\times$ & 31.84 & .3100 & 5.78 & 1.149 & 22.78 \\
 & RRSD ($W$\,64) & \setting{$\tau$\,0.2, $K$\,8} & \textbf{12.73} & \textbf{7.90$\times$} & 31.90 & .3100 & 5.76 & 1.170 & 22.77 \\
\bottomrule
\end{tabular}
\end{adjustbox}
\end{minipage}
\end{adjustbox}
\end{center}

%% file: tables/omni/tabC1_draft_coco5k.tex
\begin{table}[!htbp]
\centering
\caption{\textbf{Draft-based speculative decoding on MS-COCO 5k with vLLM-Omni.}
Reproduction of main-paper Table~2 with the CNet draft models of LANTERN~\cite{jang2025lantern}; RRSD uses the
RRSD-Tree verifier. $\dagger$ Spd reproduces the main paper's MS-COCO speedups
measured with the native PyTorch implementation, for reference.
For each generator, the highest MAL is bolded and the second-highest is underlined.}
\label{tab:omni_draft_coco}
\footnotesize
\setlength{\tabcolsep}{3.2pt}
\begin{adjustbox}{max width=\textwidth}
\begin{tabular}{lllccccccccc}
\toprule
& & & \multicolumn{2}{c}{Efficiency} & \multicolumn{7}{c}{Image quality} \\
\cmidrule(lr){4-5} \cmidrule(lr){6-12}
Gen. & Method & \shortstack{Extra\\settings} & MAL$\uparrow$ & Spd$\uparrow$\,(main)$^{\dagger}$ & FID$\downarrow$ & IS$\uparrow$ & CLIP$\uparrow$ & HPS$\uparrow$ & AS$\uparrow$ & IR$\uparrow$ & Pick$\uparrow$ \\
\midrule
\multirow{5}{*}{\shortstack[l]{LlamaGen\\XL\\Stage 2}} & AR & \setting{} & 1.00 & 1.00$\times$ & 47.18 & 20.98 & 28.00 & .2259 & 5.79 & $-$.361 & 20.57 \\
 & LANTERN & \setting{} & 2.37 & \textbf{1.73$\times$} & 53.93 & 18.61 & 27.82 & .2087 & 5.48 & $-$.555 & 20.12 \\
 & LANTERN++ & \setting{} & \underline{2.69} & \underline{1.65$\times$} & 44.05 & 22.98 & 28.14 & .2290 & 5.81 & $-$.317 & 20.67 \\
 & COOL-SD & \setting{} & 2.64 & 1.54$\times$ & 43.41 & 22.78 & 28.11 & .2297 & 5.82 & $-$.300 & 20.69 \\
 & \textbf{RRSD} & \setting{$\tau$\,0.7, $K$\,4} & \textbf{2.90} & \underline{1.65$\times$} & 50.48 & 21.19 & 28.00 & .2205 & 5.68 & $-$.400 & 20.51 \\
\midrule
\multirow{5}{*}{\shortstack[l]{Anole\\7B}} & AR & \setting{= Table 1 AR} & 1.00 & 1.00$\times$ & 21.56 & 28.71 & 30.69 & .2346 & 5.15 & $-$.038 & 20.60 \\
 & LANTERN & \setting{$k$\,100, $\delta$\,0.5} & 1.76 & 1.14$\times$ & 24.50 & 26.62 & 30.35 & .2312 & 5.09 & $-$.157 & 20.24 \\
 & LANTERN++ & \setting{} & \underline{3.44} & \underline{1.75$\times$} & 26.76 & 26.11 & 30.07 & .2235 & 5.09 & $-$.213 & 20.32 \\
 & COOL-SD & \setting{} & 3.18 & 1.56$\times$ & 25.19 & 26.80 & 30.30 & .2278 & 5.12 & $-$.139 & 20.38 \\
 & \textbf{RRSD} & \setting{$\tau$\,0.7, $K$\,4} & \textbf{3.72} & \textbf{1.81$\times$} & 26.84 & 26.62 & 30.10 & .2224 & 5.07 & $-$.232 & 20.30 \\
\bottomrule
\end{tabular}
\end{adjustbox}
\end{table}

%% file: tables/omni/tabC2_draft_parti.tex
\begin{table}[!htbp]
\centering
\caption{\textbf{Draft-based speculative decoding on PartiPrompts with vLLM-Omni.}
Same generators, methods and settings as Table~\ref{tab:omni_draft_coco}; FID and IS are not reported because
PartiPrompts has no reference images. $\dagger$ Spd repeats the main paper's
MS-COCO speedups measured with the native PyTorch implementation, for reference;
these are not PartiPrompts timing measurements.}
\label{tab:omni_draft_parti}
\footnotesize
\setlength{\tabcolsep}{3.2pt}
\begin{adjustbox}{max width=\textwidth}
\begin{tabular}{lllccccccc}
\toprule
& & & \multicolumn{2}{c}{Efficiency} & \multicolumn{5}{c}{Image quality} \\
\cmidrule(lr){4-5} \cmidrule(lr){6-10}
Gen. & Method & \shortstack{Extra\\settings} & MAL$\uparrow$ & Spd$\uparrow$\,(main)$^{\dagger}$ & CLIP$\uparrow$ & HPS$\uparrow$ & AS$\uparrow$ & IR$\uparrow$ & Pick$\uparrow$ \\
\midrule
\multirow{5}{*}{\shortstack[l]{LlamaGen\\XL\\Stage 2}} & AR & \setting{} & 1.00 & 1.00$\times$ & 27.99 & .2215 & 5.60 & $-$.499 & 20.57 \\
 & LANTERN & \setting{} & 2.39 & \textbf{1.73$\times$} & 27.68 & .2031 & 5.25 & $-$.748 & 20.07 \\
 & LANTERN++ & \setting{} & \underline{2.70} & \underline{1.65$\times$} & 28.01 & .2187 & 5.56 & $-$.511 & 20.55 \\
 & COOL-SD & \setting{} & 2.65 & 1.54$\times$ & 28.14 & .2197 & 5.54 & $-$.499 & 20.58 \\
 & \textbf{RRSD} & \setting{$\tau$\,0.7, $K$\,4} & \textbf{2.98} & \underline{1.65$\times$} & 27.98 & .2138 & 5.47 & $-$.577 & 20.45 \\
\midrule
\multirow{5}{*}{\shortstack[l]{Anole\\7B}} & AR & \setting{= Table 1 AR} & 1.00 & 1.00$\times$ & 31.23 & .2368 & 5.21 & .112 & 20.82 \\
 & LANTERN & \setting{$k$\,100, $\delta$\,0.5} & 1.83 & 1.14$\times$ & 30.43 & .2283 & 5.13 & $-$.146 & 20.35 \\
 & LANTERN++ & \setting{} & \underline{3.47} & \underline{1.75$\times$} & 30.61 & .2273 & 5.16 & $-$.097 & 20.62 \\
 & COOL-SD & \setting{} & 3.20 & 1.56$\times$ & 30.76 & .2296 & 5.19 & $-$.032 & 20.62 \\
 & \textbf{RRSD} & \setting{$\tau$\,0.7, $K$\,4} & \textbf{3.85} & \textbf{1.81$\times$} & 30.41 & .2237 & 5.16 & $-$.186 & 20.54 \\
\bottomrule
\end{tabular}
\end{adjustbox}
\end{table}

%% file: tables/omni/tabD1_throughput_self.tex
\begin{center}
\begin{adjustbox}{max totalsize={\linewidth}{.85\textheight}}
\begin{minipage}{\linewidth}
\centering
\captionof{table}{\textbf{Throughput under load on one H100 with vLLM-Omni: self-speculative decoding.}
Generated image tokens per second and speedup over AR of the same generator at the same concurrency $c$.
For each generator, concurrency, and metric, we select the best RRSD result
across window sizes and compare it with the baselines. The best and
second-best efficiency results are shown in bold and underlined, respectively.}
\label{tab:omni_throughput}
\scriptsize
\setlength{\tabcolsep}{4pt}
\renewcommand{\arraystretch}{1.0}

\begin{tabular}{llrrrrrrrr}
\toprule
& & \multicolumn{2}{c}{$c=1$} & \multicolumn{2}{c}{$c=8$} & \multicolumn{2}{c}{$c=16$} & \multicolumn{2}{c}{$c=32$} \\
\cmidrule(lr){3-4} \cmidrule(lr){5-6} \cmidrule(lr){7-8} \cmidrule(lr){9-10}
Gen. & Method & tok/s & $\times$AR & tok/s & $\times$AR & tok/s & $\times$AR & tok/s & $\times$AR \\
\midrule
\multirow{10}{*}{\shortstack[l]{LlamaGen\\XL\\Stage 2}} & AR & 170 & 1.00$\times$ & 1{,}080 & 1.00$\times$ & 1{,}835 & 1.00$\times$ & 2{,}814 & 1.00$\times$ \\
  & SJD ($W$\,16) & 214 & 1.25$\times$ & 1{,}256 & 1.18$\times$ & 1{,}884 & 1.06$\times$ & 2{,}574 & 0.95$\times$ \\ 
  & SCD ($W$\,64) & 244 & 1.42$\times$ & 1{,}008 & 0.94$\times$ & 1{,}281 & 0.71$\times$ & 1{,}567 & 0.48$\times$ \\ 
 & SJD-PAC ($W$\,64) & 172 & 1.01$\times$ & 847 & 0.78$\times$ & 1{,}156 & 0.63$\times$ & 1{,}339 & 0.48$\times$ \\
  & GSD ($W$\,16) & 305 & 1.59$\times$ & 1{,}807 & 1.48$\times$ & \underline{2{,}728} & 1.31$\times$ & \underline{3{,}655} & \underline{1.15$\times$} \\ 
  & CSD ($W$\,16) & 227 & 1.32$\times$ & 1{,}302 & 1.23$\times$ & 1{,}910 & 1.08$\times$ & 2{,}655 & 0.98$\times$ \\ 
 & PJD ($c$\,8, $W$\,8) & \underline{387} & \underline{2.01$\times$} & \underline{1{,}964} & \underline{1.61$\times$} &  2{,}718 &  \underline{1.32$\times$} &  3{,}377 & 1.06$\times$ \\

\cmidrule(lr){2-10}
 & RRSD ($W$\,16) & 461 & 2.71$\times$ & 2{,}616 & 2.42$\times$ & \textbf{3{,}835} & \textbf{2.11$\times$} & \textbf{5{,}177} & \textbf{1.89$\times$} \\
 & RRSD ($W$\,32) & 546 &  \textbf{3.18$\times$} & \textbf{2{,}781} & \textbf{2.59$\times$} & 3{,}746 & 2.06$\times$ & 4{,}781 & 1.75$\times$ \\
  & RRSD ($W$\,64) & \textbf{599} & 3.12$\times$ & 2{,}230 & 1.82$\times$ & 2{,}933 & 1.41$\times$ & 3{,}304 & 1.01$\times$ \\ 
\midrule
\multirow{10}{*}{\shortstack[l]{Lumina\\mGPT}} & AR & 95 & 1.00$\times$ & 542 & 1.00$\times$ & \overcap & \overcap & \overcap & \overcap \\
 & SJD ($W$\,16) & 161 & 1.83$\times$ & 794 & 1.55$\times$ & \overcap & \overcap & \overcap & \overcap \\
 & SCD ($W$\,64) & 261 & 2.99$\times$ & 638 & 1.27$\times$ & \overcap & \overcap & \overcap & \overcap \\
 & SJD-PAC ($W$\,64) & 210 & 2.20$\times$ & 471 & 0.87$\times$ & \overcap & \overcap & \overcap & \overcap \\
 & GSD ($W$\,16) & 231 & 2.80$\times$ & \underline{1{,}083} & \underline{2.27$\times$} & \overcap & \overcap & \overcap & \overcap \\
 & CSD ($W$\,16) & 183 & 2.21$\times$ & 887 & 1.85$\times$ & \overcap & \overcap & \overcap & \overcap \\
 & PJD ($c$\,9, $W$\,8) & \underline{277} & \underline{3.36$\times$} & 720 & 1.51$\times$ & \overcap & \overcap & \overcap & \overcap \\
\cmidrule(lr){2-10}
 & RRSD ($W$\,16) & 352 & 3.99$\times$ & 1{,}548 & \textbf{3.03$\times$} & \overcap & \overcap & \overcap & \overcap \\
 & RRSD ($W$\,32) & 487 & 5.11$\times$ & \textbf{1{,}570} & 2.90$\times$ & \overcap & \overcap & \overcap & \overcap \\
 & RRSD ($W$\,64) & \textbf{614} & \textbf{6.44$\times$} & 1{,}293 & 2.39$\times$ & \overcap & \overcap & \overcap & \overcap \\
\midrule
\multirow{10}{*}{\shortstack[l]{Anole\\7B}} & AR & 88 & 1.00$\times$ & 563 & 1.00$\times$ & 967 & 1.00$\times$ & 1{,}518 & 1.00$\times$ \\
 & SJD ($W$\,16) & 185 & 1.96$\times$ & 1{,}027 & 1.70$\times$ & 1{,}326 & 1.26$\times$ & 1{,}506 & 0.90$\times$ \\
 & SCD ($W$\,64) & 284 & 3.10$\times$ & 752 & 1.23$\times$ & 784 & 0.73$\times$ & 807 & 0.47$\times$ \\
 & SJD-PAC ($W$\,64) & 232 & 2.48$\times$ & 639 & 1.07$\times$ & 668 & 0.64$\times$ & 701 & 0.42$\times$ \\
 & GSD ($W$\,16) & 247 & 2.81$\times$ & 1{,}307 & 2.32$\times$ & 1{,}702 & 1.76$\times$ & \underline{2{,}001} & \underline{1.32$\times$} \\
 & CSD ($W$\,16) & 240 & 2.51$\times$ & 1{,}311 & 2.05$\times$ & 1{,}682 & 1.53$\times$ & 1{,}916 & 1.11$\times$ \\
 & PJD ($c$\,8, $W$\,8) & \underline{299} & \underline{3.40$\times$} & \underline{1{,}502} & \underline{2.67$\times$} & \underline{2{,}012} & \underline{1.93$\times$} & \overcap & \overcap \\
\cmidrule(lr){2-10}
 & RRSD ($W$\,16) & 344 & 3.75$\times$ & \textbf{1{,}708} & \textbf{2.81$\times$} & \textbf{2{,}230} & \textbf{2.07$\times$} & \textbf{2{,}659} & \textbf{1.56$\times$} \\
 & RRSD ($W$\,32) & 458 & 4.99$\times$ & 1{,}664 & 2.73$\times$ & 1{,}968 & 1.83$\times$ & 2{,}201 & 1.29$\times$ \\
 & RRSD ($W$\,64) & \textbf{516} & \textbf{5.62$\times$} & 1{,}263 & 2.07$\times$ & 1{,}424 & 1.33$\times$ & 1{,}636 & 0.96$\times$ \\
\midrule
\multirow{10}{*}{\shortstack[l]{Janus\\Pro}} & AR & 131 & 1.00$\times$ & 857 & 1.00$\times$ & 1{,}496 & 1.00$\times$ & 2{,}351 & 1.00$\times$ \\
 & SJD ($W$\,16) & 229 & 1.75$\times$ & 1{,}277 & 1.49$\times$ & 1{,}638 & 1.10$\times$ & 1{,}866 & 0.79$\times$ \\
 & SCD ($W$\,64) & 289 & 1.97$\times$ & 683 & 0.69$\times$ & 726 & 0.43$\times$ & 764 & 0.28$\times$ \\
 & SJD-PAC ($W$\,64) & 195 & 1.49$\times$ & 610 & 0.71$\times$ & 666 & 0.45$\times$ & 709 & 0.30$\times$ \\
 & GSD ($W$\,16) & 330 & 2.51$\times$ & \underline{1{,}785} & \underline{2.08$\times$} & 2{,}298 & \underline{1.54$\times$} & \underline{2{,}679} & \underline{1.14$\times$} \\
 & CSD ($W$\,16) & 257 & 1.96$\times$ & 1{,}431 & 1.67$\times$ & 1{,}828 & 1.22$\times$ & 2{,}117 & 0.90$\times$ \\
 & PJD ($c$\,4, $W$\,8) & \underline{340} & \underline{2.61$\times$} & 1{,}762 & 2.05$\times$ & \underline{2{,}349} & 1.39$\times$ & 2{,}546 & 0.96$\times$ \\
\cmidrule(lr){2-10}
 & RRSD ($W$\,16) & 485 & 3.72$\times$ & 2{,}350 & 2.73$\times$ & \textbf{3{,}697} & \textbf{2.23$\times$} & \textbf{4{,}151} & \textbf{1.58$\times$} \\
 & RRSD ($W$\,32) & 691 & 5.27$\times$ & \textbf{2{,}445} & \textbf{2.85$\times$} & 2{,}854 & 1.91$\times$ & 3{,}169 & 1.35$\times$ \\
 & RRSD ($W$\,64) & \textbf{830} & \textbf{5.65$\times$} & 1{,}820 & 1.85$\times$ & 2{,}260 & 1.37$\times$ & 2{,}481 & 0.94$\times$ \\
\midrule
\multirow{10}{*}{\shortstack[l]{GLM\\Image}} & AR & 116 & 1.00$\times$ & 873 & 1.00$\times$ & 1{,}711 & 1.00$\times$ & 3{,}318 & 1.00$\times$ \\
 & SJD ($W$\,16) & 376 & 3.25$\times$ & 2{,}250 & 2.58$\times$ & 3{,}797 & 2.22$\times$ & 5{,}304 & 1.60$\times$ \\
 & SCD ($W$\,64) & \underline{675} & \underline{5.84$\times$} & \underline{2{,}619} & \underline{3.00$\times$} & 3{,}189 & 1.96$\times$ & 3{,}469 & 1.09$\times$ \\
 & SJD-PAC ($W$\,64) & 436 & 3.84$\times$ & 1{,}803 & 2.01$\times$ & 2{,}152 & 1.22$\times$ & 2{,}396 & 0.70$\times$ \\
 & GSD ($W$\,16) & 415 & 3.59$\times$ & 2{,}460 & 2.82$\times$ & 4{,}119 & 2.41$\times$ & 5{,}779 & 1.74$\times$ \\
 & CSD ($W$\,16) & 432 & 3.74$\times$ & 2{,}605 & 2.98$\times$ & \underline{4{,}324} & \underline{2.53$\times$} & \underline{6{,}106} & \underline{1.84$\times$} \\
 & PJD ($c$\,8, $W$\,8) & 265 & 2.44$\times$ & 1{,}489 & 1.81$\times$ & 2{,}396 & 1.49$\times$ & 3{,}218 & 1.03$\times$ \\
\cmidrule(lr){2-10}
 & RRSD ($W$\,16) & 466 & 4.19$\times$ & 3{,}064 & 3.62$\times$ & 4{,}739 & 2.91$\times$ & \textbf{6{,}583} & \textbf{2.07$\times$} \\
 & RRSD ($W$\,32) & 699 & 6.27$\times$ & \textbf{3{,}940} & \textbf{4.39$\times$} & \textbf{5{,}045} & \textbf{3.03$\times$} & 5{,}783 & 1.78$\times$ \\
 & RRSD ($W$\,64) & \textbf{890} & \textbf{8.20$\times$} & 3{,}456 & 4.08$\times$ & 4{,}088 & 2.45$\times$ & 4{,}435 & 1.36$\times$ \\
\bottomrule
\end{tabular}

\par\smallskip
{\scriptsize $\ddagger$ Not measured: the requested concurrency exceeds the available GPU memory capacity.\par}
\end{minipage}
\end{adjustbox}
\end{center}

%% file: tables/omni/tabE_omni_vs_hf.tex
\begin{table}[!htbp]
\centering
\caption{\textbf{vLLM-Omni vs.\ the PyTorch implementation.} Generated image tokens per second at concurrency 1
on one H100 per runtime, their ratio, and MAL on each side; each pair uses the same method options.
}
\label{tab:omni_vs_hf}
\footnotesize
\setlength{\tabcolsep}{4pt}
\renewcommand{\arraystretch}{1.5}
\begin{tabular}{llrrrrr}
\toprule
& & \multicolumn{2}{c}{tok/s} & & \multicolumn{2}{c}{MAL} \\
\cmidrule(lr){3-4} \cmidrule(lr){6-7}
Gen. & Method & vLLM-Omni & PyTorch & Omni/PyTorch & vLLM-Omni & PyTorch \\
\midrule
\multirow{2}{*}{\shortstack[l]{LlamaGen\\XL\\Stage 2}} & AR & 170 & 64 & 2.65$\times$ & 1.00 & 1.00 \\
 & \textbf{RRSD} & 758 & 351 & 2.16$\times$ & 7.23 & 7.24 \\
\midrule
\multirow{2}{*}{\shortstack[l]{Lumina\\mGPT}} & AR & 95 & 23 & 4.17$\times$ & 1.00 & 1.00 \\
 & \textbf{RRSD} & 603 & 82 & 7.31$\times$ & 11.17 & 11.10 \\
\bottomrule
\end{tabular}
\par\smallskip{\scriptsize LlamaGen RRSD and Lumina-mGPT RRSD use the default schedule on both sides (speculation to the end of the image), unlike the paper-interval rows of Tables~\ref{tab:omni_coco} and~\ref{tab:omni_throughput}. Lumina-mGPT: $N=40$ PyTorch prompt pairs. Lumina-mGPT RRSD MAL is compared on the 40 prompts run by both sides. MAL is the ratio of totals on both sides.\par}
\end{table}

%% file: tables/omni/tabF_ablation.tex
\begin{table}[!htbp]
\centering
\caption{\textbf{RRSD ablations on LlamaGen-XL with vLLM-Omni.}
The reference uses Target Resampling and First-Hit Selection with
$K=32$, $\tau=0.7$, and $W=64$. Each row changes only the indicated
setting. Steps denotes the mean number of target-model forward passes
per image.}
\label{tab:omni_ablation}
\footnotesize
\setlength{\tabcolsep}{2pt}
\renewcommand{\arraystretch}{1.05}
\begin{tabular*}{\linewidth}{@{\extracolsep{\fill}}lrrrrrrr@{}}
\toprule
Setting & MAL$\uparrow$ & Steps$\downarrow$ & CLIP$\uparrow$ & HPS$\uparrow$ & AS$\uparrow$ & IR$\uparrow$ & Pick$\uparrow$ \\
\midrule
AR & 1.00 & 1024.0 & 29.05 & .2379 & 5.80 & $-$.135 & 20.77 \\
\textbf{RRSD (reference)} & 7.37 & 139.0 & 29.02 & .2416 & 5.92 & $-$.006 & 20.94 \\
\midrule
\multicolumn{8}{@{}l}{\textit{Components}} \\
w/o Adaptive Continuation & 6.45 & 158.8 & 29.05 & .2410 & 5.91 & $-$.041 & 20.95 \\
w/o Deferred Correction & 7.79 & 131.5 & 29.07 & .2417 & 5.94 & $-$.040 & 20.93 \\
w/o State Update & 7.89 & 129.8 & 28.94 & .2405 & 5.96 & $-$.040 & 20.93 \\
\midrule
\multicolumn{8}{@{}l}{\textit{Selection rule (first hit)}} \\
Best-of-$K$ & 7.49 & 136.7 & 29.07 & .2401 & 5.91 & $-$.030 & 20.91 \\
\midrule
\multicolumn{8}{@{}l}{\textit{Candidate distribution (target)}} \\
Residual & 4.78 & 214.0 & 28.96 & .2387 & 5.86 & $-$.103 & 20.83 \\
\midrule
\multicolumn{8}{@{}l}{\textit{Trial budget $K$ ($K=32$)}} \\
$K=1$ & 2.85 & 359.1 & 28.97 & .2404 & 5.84 & $-$.114 & 20.84 \\
$K=4$ & 4.04 & 253.3 & 28.97 & .2409 & 5.87 & $-$.078 & 20.85 \\
$K=8$ & 4.93 & 207.6 & 29.04 & .2416 & 5.87 & $-$.092 & 20.90 \\
$K=64$ & 8.65 & 118.4 & 29.00 & .2402 & 5.93 & $-$.060 & 20.91 \\
\midrule
\multicolumn{8}{@{}l}{\textit{Threshold $\tau$ ($\tau=0.7$)}} \\
$\tau=0.1$ & 21.06 & 48.6 & 28.13 & .2208 & 6.04 & $-$.333 & 20.57 \\
$\tau=0.3$ & 17.14 & 59.7 & 28.56 & .2291 & 6.03 & $-$.180 & 20.76 \\
$\tau=0.5$ & 12.29 & 83.3 & 28.90 & .2387 & 6.01 & $-$.058 & 20.92 \\
$\tau=0.9$ & 2.54 & 403.6 & 28.91 & .2399 & 5.84 & $-$.110 & 20.82 \\
\midrule
\multicolumn{8}{@{}l}{\textit{Window $W$ ($W=64$)}} \\
$W=2$ & 1.23 & 833.0 & 29.16 & .2401 & 5.84 & $-$.108 & 20.84 \\
$W=8$ & 3.05 & 335.5 & 29.05 & .2403 & 5.89 & $-$.030 & 20.92 \\
$W=16$ & 4.62 & 221.5 & 29.03 & .2415 & 5.91 & $-$.037 & 20.92 \\
$W=32$ & 6.46 & 158.5 & 28.97 & .2415 & 5.90 & $-$.016 & 20.93 \\
\bottomrule
\end{tabular*}

\end{table}

%% file: sec/appendix_qualitative.tex
\section{More Qualitative Examples}
\label{app:qualitative}
We provide additional qualitative comparisons of autoregressive and
speculative decoding across generators.
Figures~\ref{fig:supp:a2_llamagen_landscape}--\ref{fig:supp:a2_lumina_landscape}
show self-speculative decoding results, and
Figures~\ref{fig:supp:a1_t2_llamagen} and~\ref{fig:supp:a1_t2_anole}
show draft-based decoding results.
Within each row, the methods use the same prompt and seed.
These examples allow visual comparison of text-image consistency,
composition, and detail. Speculative decoding generally retains
recognizable prompt content in the examples shown, although individual
outputs differ in appearance and some exhibit visible artifacts.

Figures~\ref{fig:supp:t3_tau} and~\ref{fig:supp:t3_k}
compare RRSD outputs across similarity thresholds $\tau$ and
replacement sampling budgets $K$, respectively.
Across the displayed settings, the images generally retain the main
subject and remain visually plausible, while composition and fine
details vary. The per-image MAL values show how token commitment
changes alongside these visual outcomes.
\clearpage

\begin{landscape}
\begin{center}
\includegraphics[width=\linewidth,height=\dimexpr\textheight-1.8cm\relax,keepaspectratio]{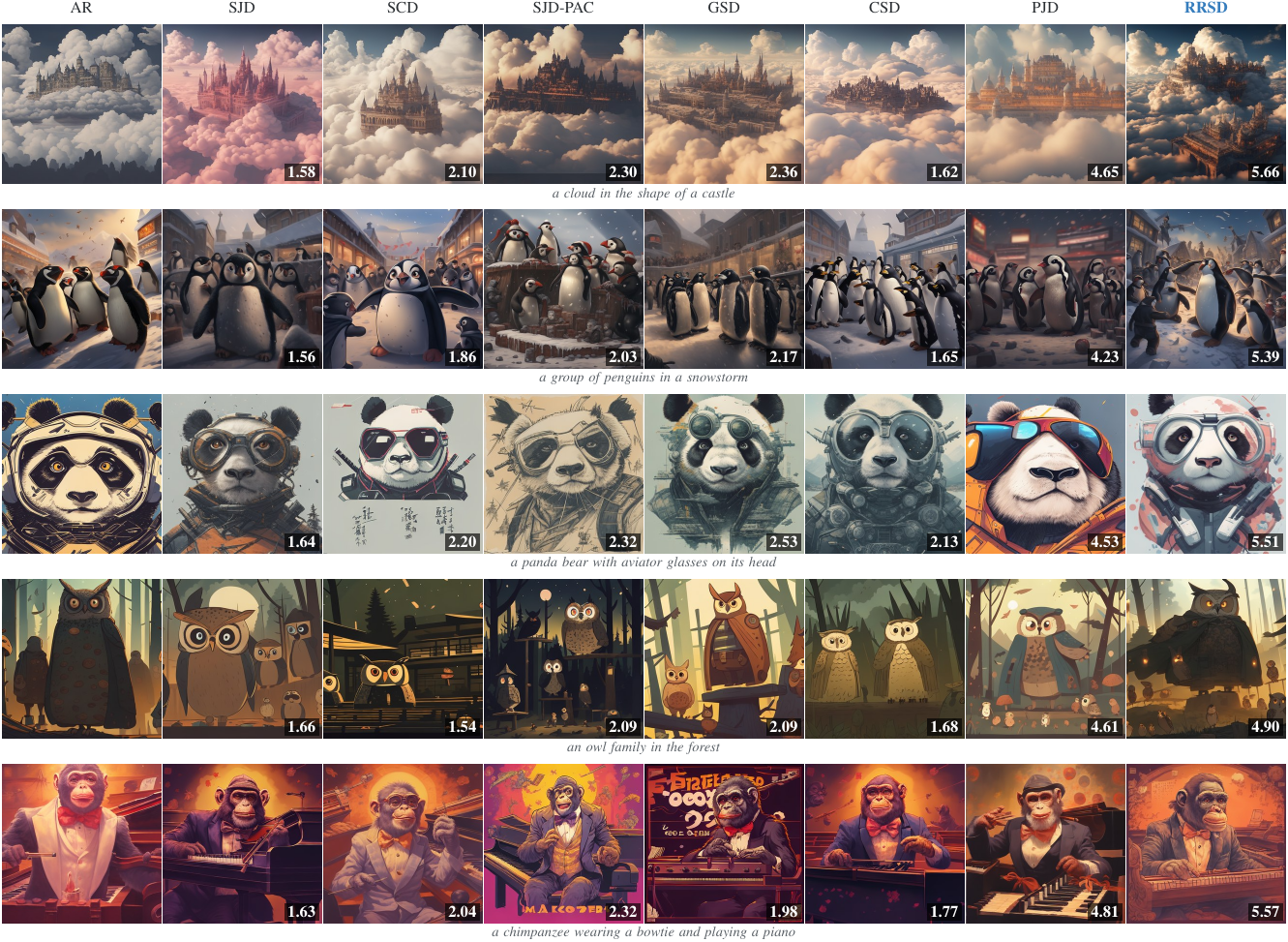}
\captionof{figure}{\textbf{Self-speculative decoding on LlamaGen-XL Stage II.} Each row shares one prompt and seed; the corner number is the MAL of that image.}\label{fig:supp:a2_llamagen_landscape}
\end{center}
\end{landscape}
\clearpage
\begin{landscape}
\begin{center}
\includegraphics[width=\linewidth,height=\dimexpr\textheight-1.8cm\relax,keepaspectratio]{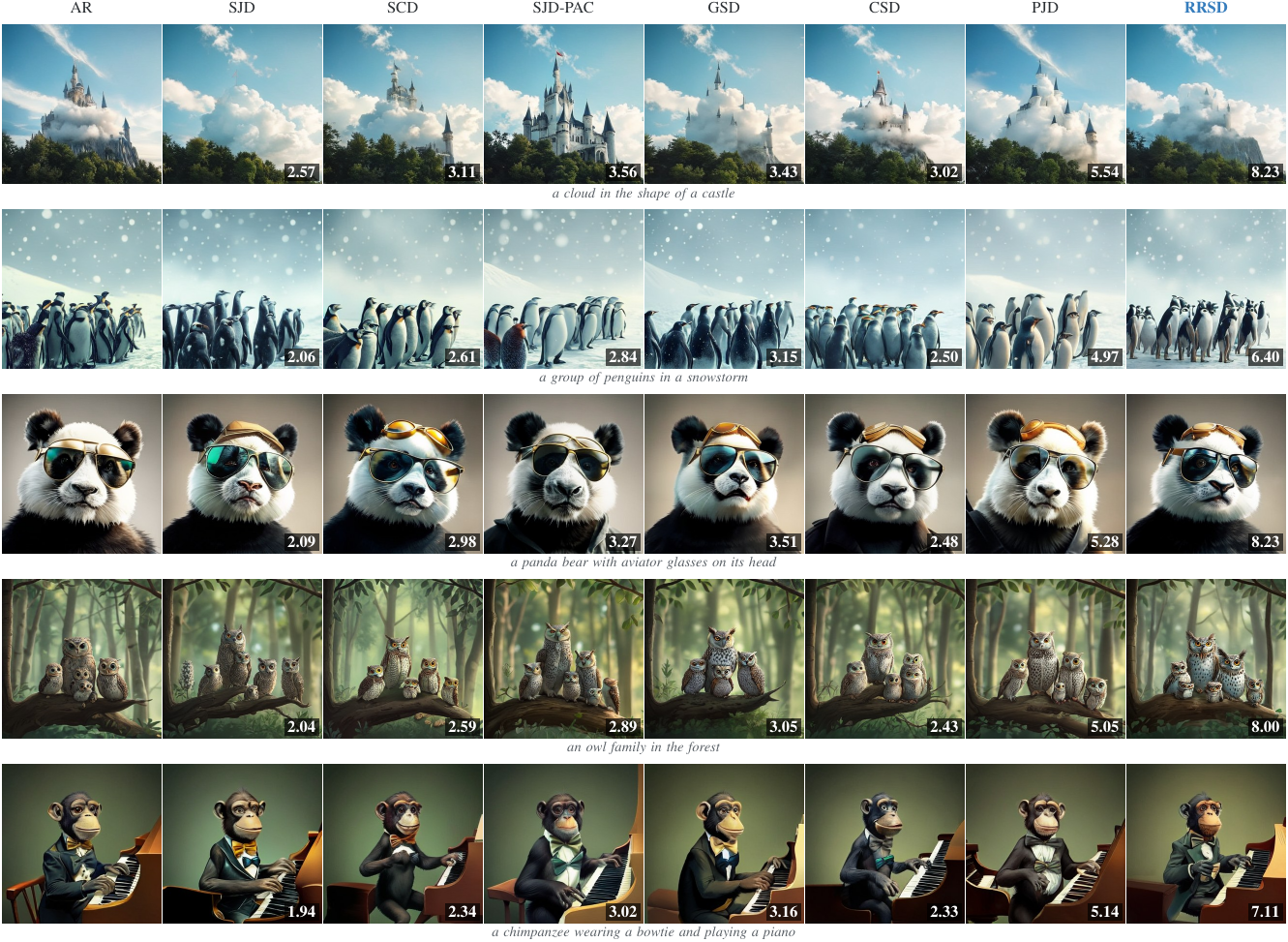}
\captionof{figure}{\textbf{Self-speculative decoding on Janus-Pro-7B.} Each row shares one prompt and seed; the corner number is the MAL of that image.}\label{fig:supp:a2_janus_landscape}
\end{center}
\end{landscape}
\clearpage
\begin{landscape}
\begin{center}
\includegraphics[width=\linewidth,height=\dimexpr\textheight-1.8cm\relax,keepaspectratio]{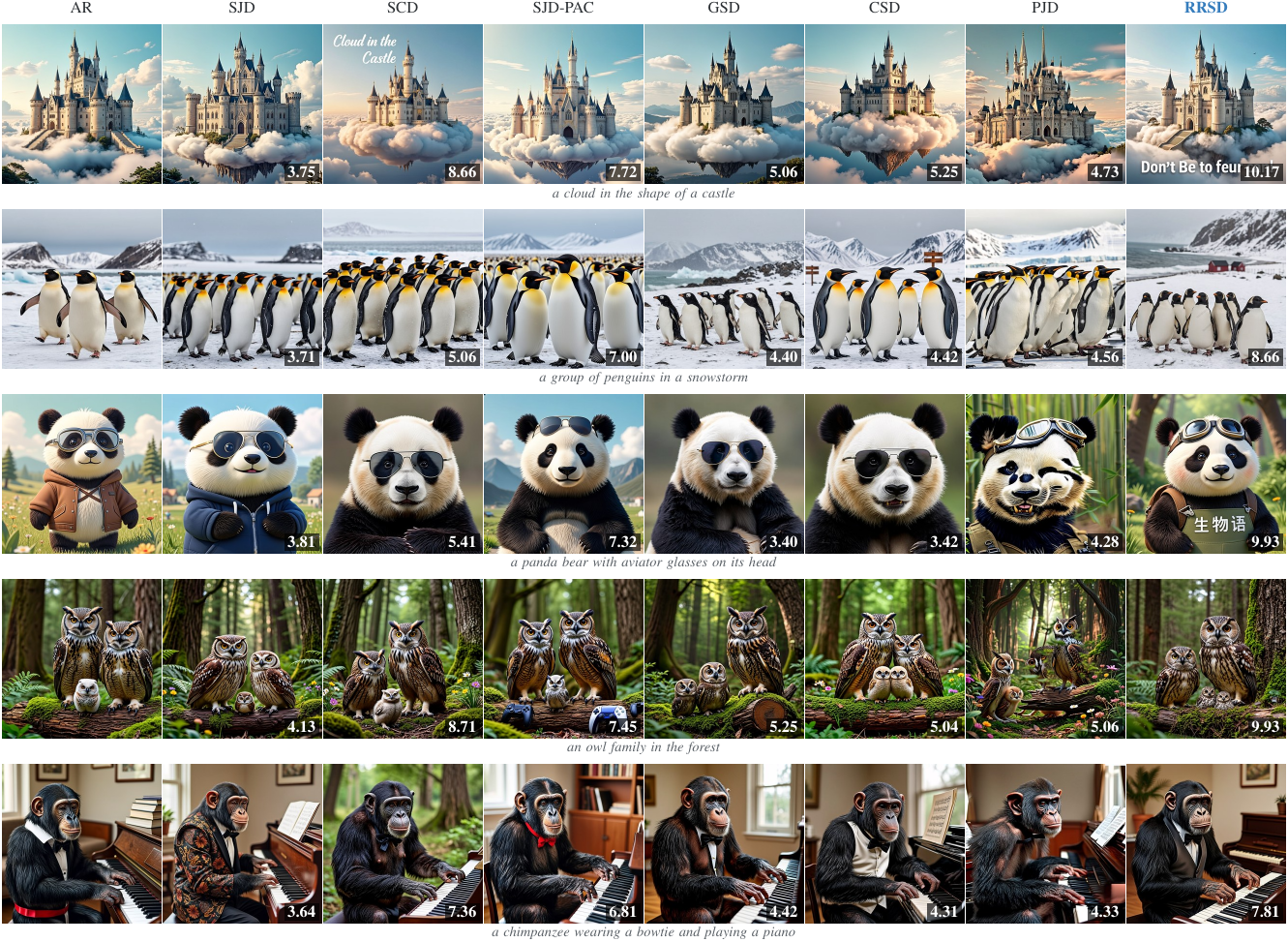}
\captionof{figure}{\textbf{Self-speculative decoding on GLM-Image.} Each row shares one prompt and seed; the corner number is the MAL of that image.}\label{fig:supp:a2_glm_landscape}
\end{center}
\end{landscape}
\clearpage
\begin{landscape}
\begin{center}
\includegraphics[width=\linewidth,height=\dimexpr\textheight-1.8cm\relax,keepaspectratio]{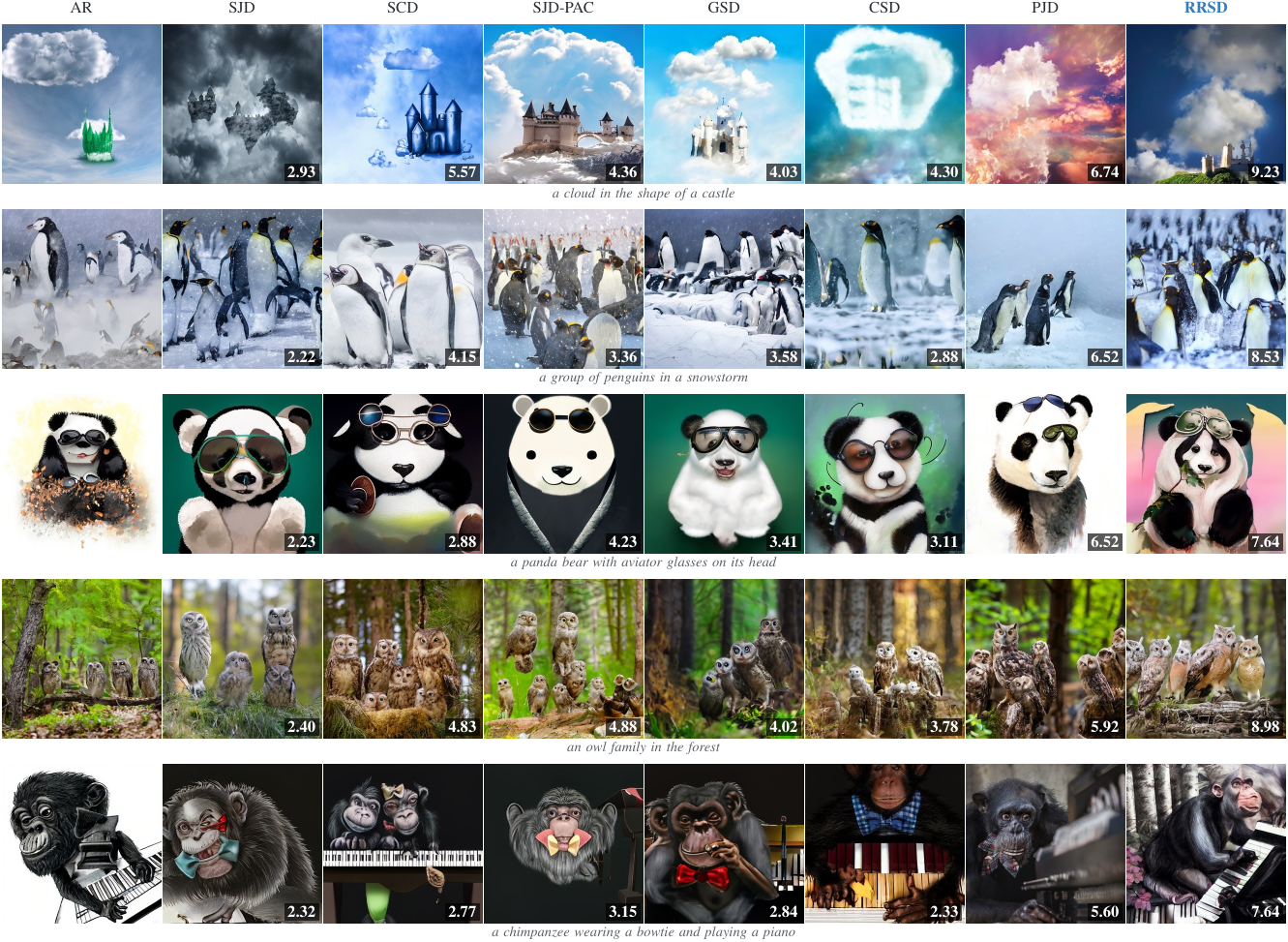}
\captionof{figure}{\textbf{Self-speculative decoding on Anole-7B.} Each row shares one prompt and seed; the corner number is the MAL of that image.}\label{fig:supp:a2_anole_landscape}
\end{center}
\end{landscape}
\clearpage
\begin{landscape}
\begin{center}
\includegraphics[width=\linewidth,height=\dimexpr\textheight-1.8cm\relax,keepaspectratio]{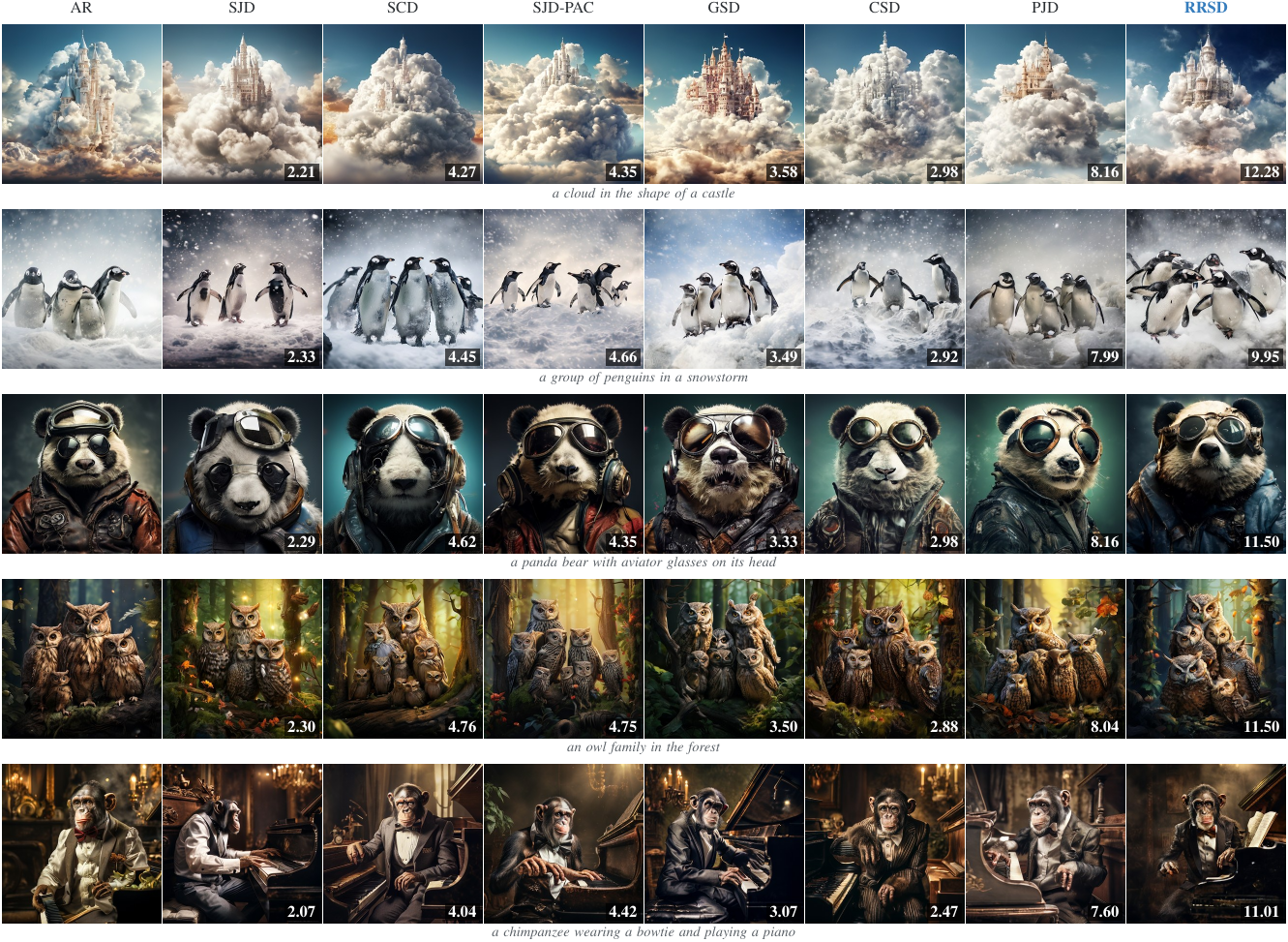}
\captionof{figure}{\textbf{Self-speculative decoding on Lumina-mGPT 7B.} Each row shares one prompt and seed; the corner number is the MAL of that image.}\label{fig:supp:a2_lumina_landscape}
\end{center}
\end{landscape}
\clearpage
\begin{center}
\includegraphics[width=\linewidth,height=\dimexpr\textheight-5.5cm\relax,keepaspectratio]{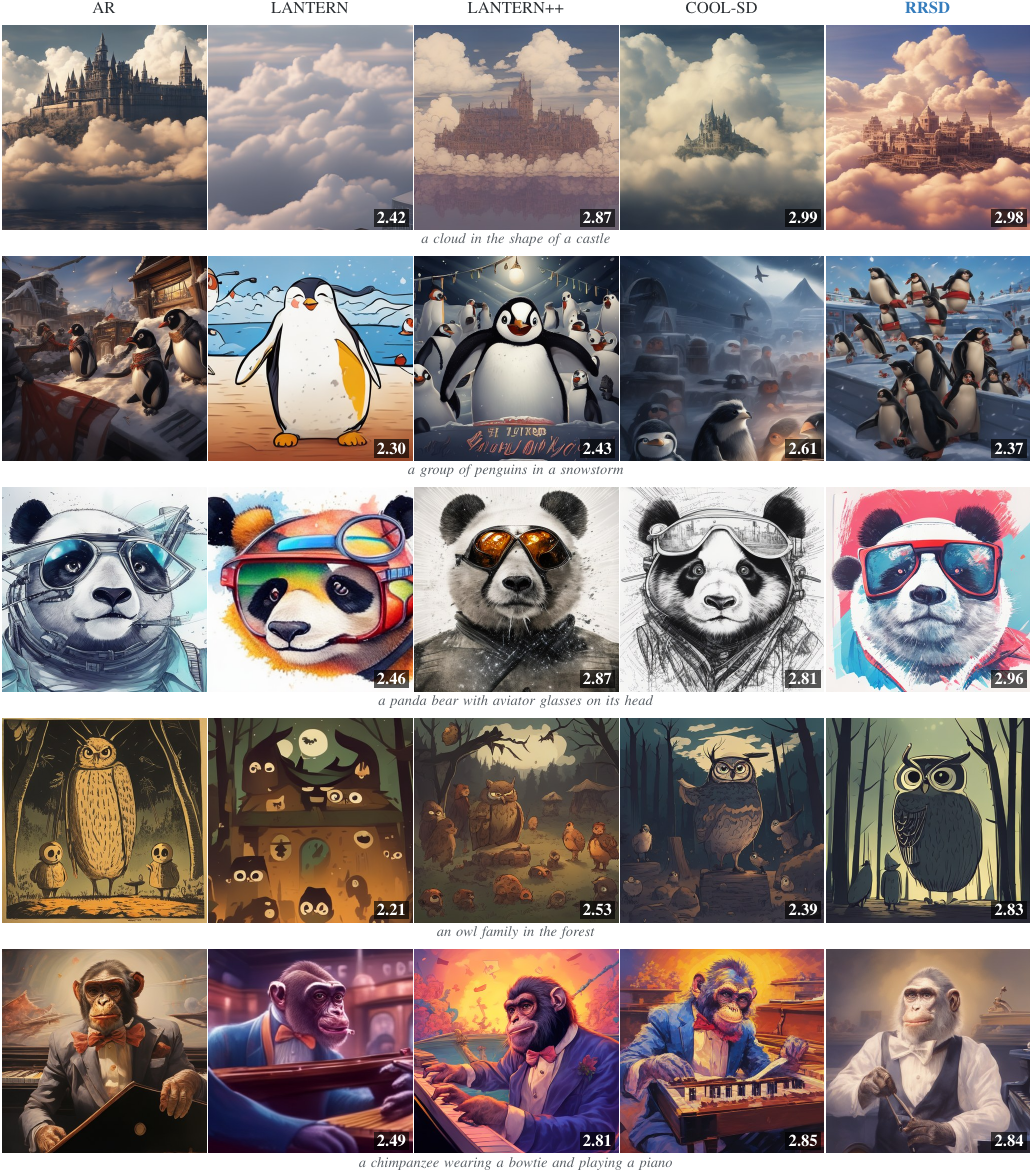}
\captionof{figure}{\textbf{Draft-based decoding on LlamaGen-XL Stage II.} Each row shares one prompt and seed; the corner number is the MAL of that image.}\label{fig:supp:a1_t2_llamagen}
\end{center}
\clearpage
\begin{center}
\includegraphics[width=\linewidth,height=\dimexpr\textheight-5.5cm\relax,keepaspectratio]{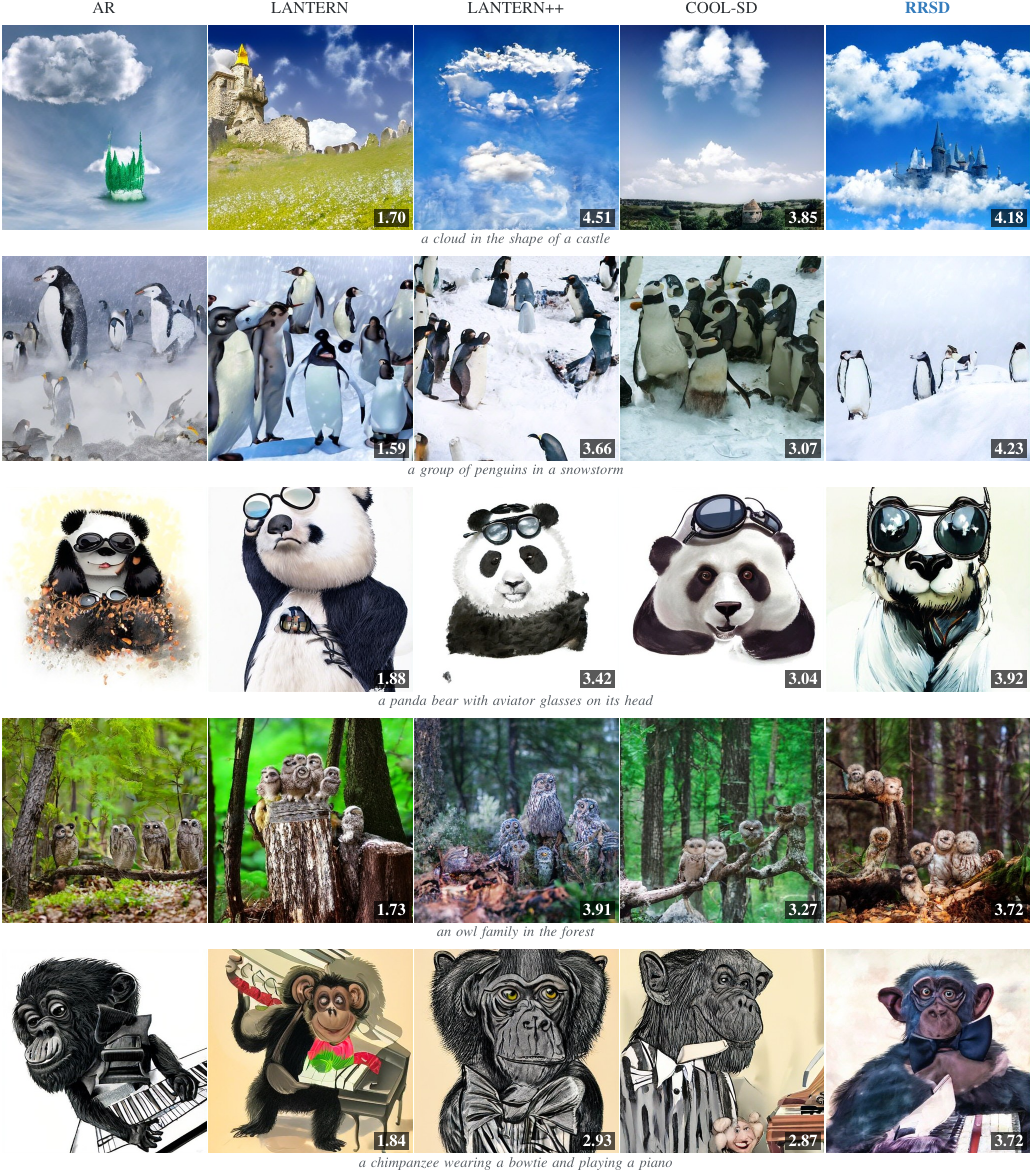}
\captionof{figure}{\textbf{Draft-based decoding on Anole-7B.} Each row shares one prompt and seed; the corner number is the MAL of that image.}\label{fig:supp:a1_t2_anole}
\end{center}
\clearpage
\begin{center}
\includegraphics[width=\linewidth,height=\dimexpr\textheight-2.5cm\relax,keepaspectratio]{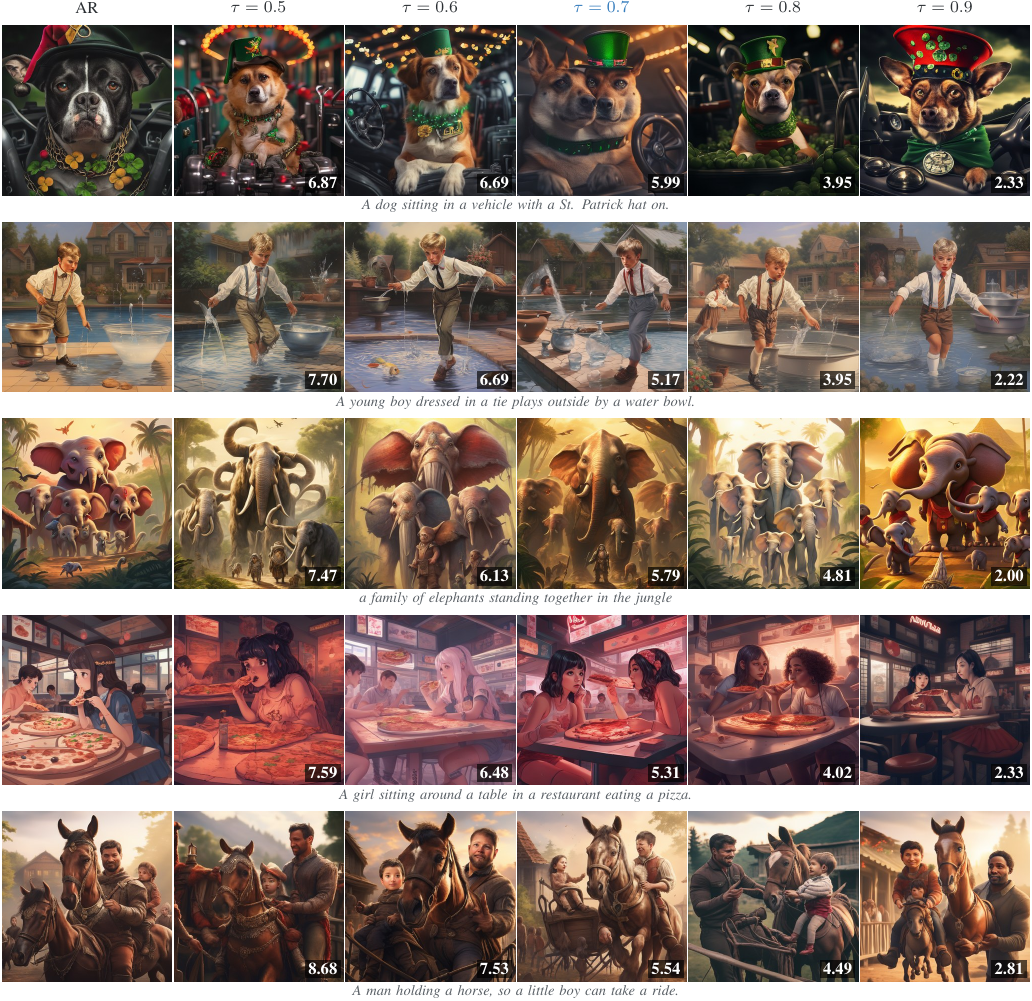}
\captionof{figure}{\textbf{Similarity threshold $\tau$ (LlamaGen-XL Stage II, MS-COCO).} $K=32$. Each row shares one prompt and seed; the corner number is the MAL of that image.}\label{fig:supp:t3_tau}
\end{center}
\clearpage
\begin{center}
\includegraphics[width=\linewidth,height=\dimexpr\textheight-2.5cm\relax,keepaspectratio]{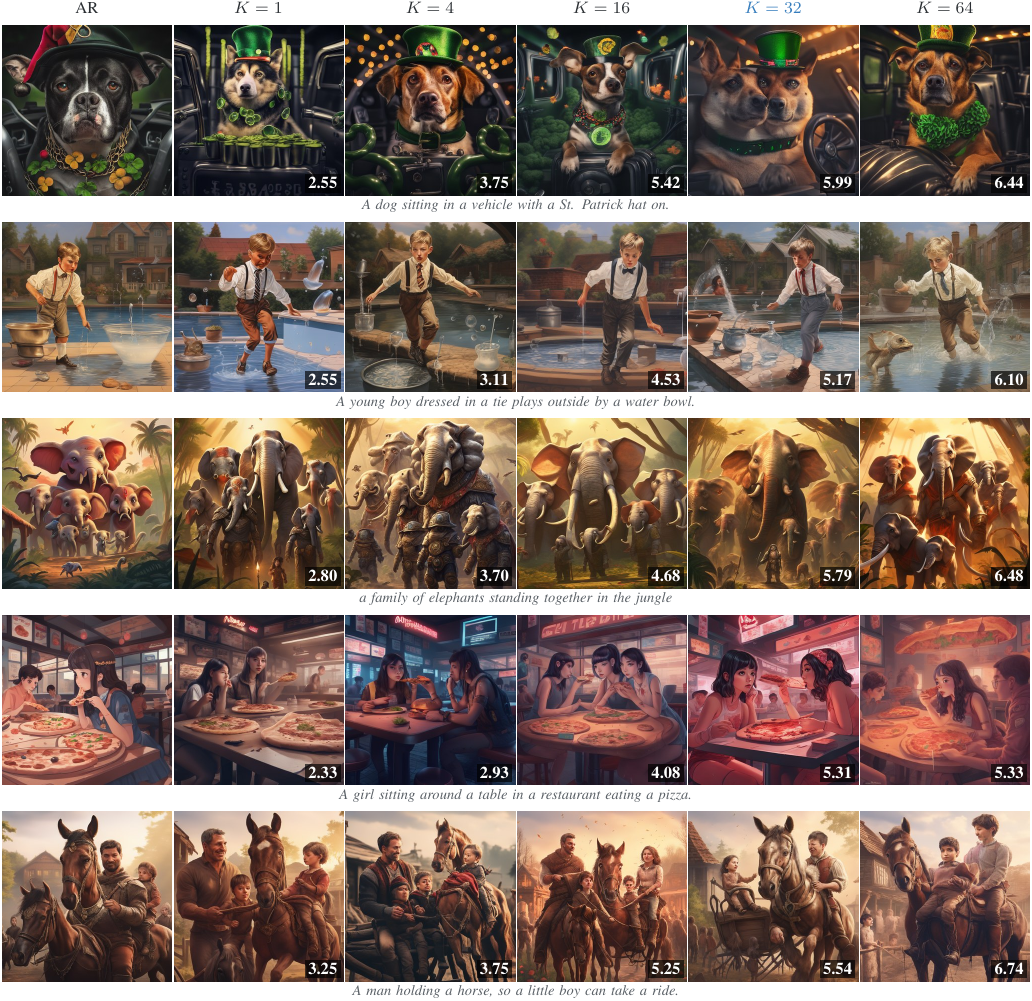}
\captionof{figure}{\textbf{Trial budget $K$ (LlamaGen-XL Stage II, MS-COCO).} $\tau=0.7$. Each row shares one prompt and seed; the corner number is the MAL of that image.}\label{fig:supp:t3_k}
\end{center}
\clearpage